\documentclass[11pt,letterpaper]{article}
\usepackage[margin=1in,top=.93in,bottom=.92in,headheight=14pt,headsep=13pt,footskip=26pt]{geometry}
\usepackage{amsmath,amssymb,amsthm,booktabs,array,graphicx,xcolor,tikz}
\definecolor{ink}{RGB}{28,49,74}
\definecolor{teal}{RGB}{0,101,105}
\definecolor{rust}{RGB}{152,66,17}
\definecolor{pale}{RGB}{237,246,245}
\usepackage[colorlinks=true,linkcolor=teal,citecolor=teal,urlcolor=teal,
  pdfauthor={Guobiao Wang},
  pdftitle={Learning After Commitment: Minimax Rates for Irreversible Shortlists Across Related Bandits},
  bookmarksnumbered=true]{hyperref}
\newtheorem{theorem}{Theorem}
\newtheorem{lemma}[theorem]{Lemma}

\newtheorem{corollary}[theorem]{Corollary}
\newcommand{\E}{\mathbb E}
\newcommand{\Prb}{\mathbb P}
\newcommand{\ind}{\mathbf 1}
\newcommand{\calH}{\mathcal H}
\newcommand{\cP}{\mathcal P}
\newcommand{\Bern}{\operatorname{Bern}}
\newcommand{\Bin}{\operatorname{Bin}}
\newcommand{\KL}{\operatorname{KL}}
\newcommand{\kl}{\operatorname{kl}}
\newcommand{\Var}{\operatorname{Var}}

\newcommand{\Sync}{R^{\mathrm{sim}}_k}
\newcommand{\Stag}{R^{\mathrm{stag}}_k}
\newcommand{\base}{\mathcal E}

\newcommand{\setm}{[m]}
\newcommand{\logp}{\log_{+}}
\newcommand{\ceil}[1]{\left\lceil #1\right\rceil}
\newcommand{\floor}[1]{\left\lfloor #1\right\rfloor}
\newcommand{\mhead}[1]{\par\smallskip\noindent\textbf{#1}\enspace}
\newcommand{\runname}{Learning After Commitment}
\makeatletter
\def\ps@paper{%
 \def\@oddhead{\small\sffamily\color{ink}\runname\hfil\color{teal}Minimax rates for irreversible shortlists}%
 \let\@evenhead\@oddhead
 \def\@oddfoot{\hfil\small\sffamily\thepage\hfil}\let\@evenfoot\@oddfoot}
\makeatother
\allowdisplaybreaks[1]
\begin{document}
\thispagestyle{plain}
\begin{center}
{\color{ink}\LARGE\bfseries Learning After Commitment\par}
\vspace{5pt}
{\large\bfseries Minimax Rates for Irreversible Shortlists Across Related Bandits\par}
\vspace{10pt}
{\normalsize Guobiao Wang\par}
{\small Columbia University, New York, NY, USA\quad
\href{mailto:gw2512@columbia.edu}{\texttt{gw2512@columbia.edu}}\par}
\end{center}

\begin{abstract}
Staggering irreversible shortlists can reduce minimax regret across related tasks. We consider \(m\) bandits with \(m\) actions each. Sampling an action more than \(L\) times requires first retaining at most \(k\) actions for that task. Each observation is a Bernoulli draw with mean affine in an entry of a row-stochastic matrix. We characterize minimax average simple regret uniformly in the budget, cap, list size and tolerance on column sums for a fixed channel. As the excluded fraction \(q=1-k/m\) vanishes, staggering commitments can improve regret by a factor of order \(\log(1/q)\) under exact column sums. A fixed positive tolerance reduces the largest gain to order \(\log\log(1/q)\). With unrestricted column sums the two risks coincide exactly. A multiscale sampling rule attains the staggered rate using only retained actions after commitment. The converse controls how often an adaptive learner can identify columns whose remaining entries are safe to exclude.
\end{abstract}

\section{Introduction}

Can a learner improve its final decisions by committing to some of them early? Consider several tasks that must each retain a subset of their actions. Each task initially faces a sampling cap. Once its shortlist is binding, more observations become available. An early commitment risks an irreversible error, but its additional data may help other tasks choose their lists.

Suppose three tasks each have one hidden target. The rows of the following matrix give the target distributions across three locations.
\[
 P=\begin{pmatrix}
 .90 & .05 & .05\\
 .06 & .70 & .24\\
 .04 & .25 & .71
 \end{pmatrix}.
\]
The learner knows that each column sums to one. Suppose measurements after the first task commits establish that \(P_{11}>2/3\). Each remaining row has a maximum of at least \(1/3\), so both can safely exclude the first location. With column totals at most \(1+\beta\), this argument needs \(P_{11}>2/3+\beta\). The timing of the measurement also matters. If the first task must stop sampling excluded locations, it must keep the first location available to make this measurement.

We ask how these constraints interact in the worst case. The learner can select a column because of what it has already seen, revisit it, and use the results in every subsequent decision. A useful comparison must account for the selection of columns as well as the cost of the tasks that committed early.

\mhead{Results.}
We compare a common submission time with staggered submissions at equal budgets. We give the precise growth criterion for a diverging advantage, characterize how uncertainty in the shared constraints reduces it, and show that a random order chosen in advance achieves the minimax rate. The same rates hold when sampling a discarded action is forbidden. An exact three-task calculation shows why this last distinction can still matter at finite budgets.

\section{Model and minimax rates}\label{sec:results}

\subsection{Sampling and decisions}
Write \(\setm=\{1,\ldots,m\}\). There are \(m\) tasks and \(m\) actions. Each instance is a nonnegative matrix \(P\) whose rows sum to one. Let \(\mathcal S_m\) be this product of simplices and define
\begin{equation}
 \cP_m(\beta)=\left\{P\in\mathcal S_m:
    \max_{j\in\setm}\left|\sum_iP_{ij}-1\right|\le\beta\right\}.
 \label{eq:classes}
\end{equation}
The main parameter class is \(\cP_m=\cP_m(0)\), the doubly stochastic matrices. The channel parameters \(0<\varepsilon\le1/2\) and \(0<\delta\le 1-\varepsilon\) are fixed and known.

The learner observes \(N\) independent uniform task labels before collecting rewards. It may process the cases in any order. For a case with label \(i\), the learner can choose one action \(j\) and observe
\begin{equation}
 W\sim\Bern(\mu_{ij}),\qquad \mu_{ij}=\varepsilon+\delta P_{ij}.
 \label{eq:channel}
\end{equation}
Conditional on the labels and \(P\), different cases use independent randomness. Thus each cell has a fresh stream of outcomes, and each draw consumes one of the available cases in its row. Unused cases need not be queried.

The learner submits a nonempty list \(A_i\subseteq\setm\) of at most \(k\) actions for every row \(i\), including rows with no cases. It may pad any list to size \(k\). Before row \(i\) submits, each cell in that row can be queried at most \(L\) times. After submission we consider two sampling rules. Under \emph{full access} any action in that row may be sampled. Under \emph{retained access} only members of \(A_i\) may be sampled. Each query uses a remaining case under either rule. Its final recommendation \(\widehat j_i\) must belong to \(A_i\). A list is binding even if a later observation identifies a better action outside the list.

A simultaneous policy submits all lists at one stopping time. A staggered policy may submit them at different stopping times and in any order. Every policy may use the full label vector, all previously observed responses and independent randomization. We use \(\mathcal A^\circ\) for the class of admissible policies under protocol \(\circ\in\{\mathrm{sim},\mathrm{stag}\}\).

\mhead{Loss.}
For a parameter class \(\mathcal C\), set
\begin{align}
 \mathcal L(P,\widehat j)&=\frac{\delta}{m}\sum_i\big(M_i-P_{i,\widehat j_i}\big),
       \qquad M_i=\max_j P_{ij},\nonumber\\
 R^\circ_k(\mathcal C)&=\inf_{\pi\in\mathcal A^\circ}
                  \sup_{P\in\mathcal C}\E_P^\pi\mathcal L(P,\widehat j).
 \label{eq:risk}
\end{align}
We suppress \(N,L\) and the access rule, and write \(R^\circ_k=R^\circ_k(\cP_m)\). The expectation includes label counts. The parameter is chosen before those counts are drawn.

\mhead{Interpretation as noisy navigation.}
On a positive case, a guide \(i\) gives the conditional distribution \(P_{i\cdot}\) of one unobserved target. Probing the target succeeds with probability \(\varepsilon+\delta\), and probing any other location succeeds with probability \(\varepsilon\). The learner never sees the target label. On a negative case all locations have success probability \(\varepsilon\). The guide is uniform in either class. A rule that observes the guide, probes one location and reports a positive on success has false-positive rate \(\varepsilon\). Its loss in detection power relative to the best such rule is exactly \(\mathcal L(P,\widehat j)\). Here \(N\) counts positive training cases. Negative cases contain no unknown channel parameters in this model.

\subsection{What staggering buys}

Put \(\base=m/\sqrt N\). For \(m/2<k<m\), write
\begin{align}
 d&=m-k,\qquad q=d/m,\qquad h=1+\log(1/q),\qquad H=1+\log h,\nonumber\\
 B&=L^{-1}+(Lh)^{-1/2},\qquad
 \Gamma=\frac{N}{m^2d},\qquad
 D=\min\{h,\max\{H,1+\logp\Gamma\}\}.
 \label{eq:scales}
\end{align}
Here \(\logp x=\max(0,\log x)\) and logs are natural unless a base is indicated. The quantity \(\base\) is the cost of choosing one action per task without a binding shortlist. The factor \(B\) accounts for the cap on local evidence. The normalized budget \(\Gamma\) compares \(N\) to the cost of resolving a shift of order \(1/m\) in each of \(d\) columns.

\begin{theorem}[Simultaneous and staggered commitment]\label{thm:rates}
Fix the channel in~\eqref{eq:channel}. For all integers \(m\ge16,\ N,L\ge1\) the following bounds hold, with constants depending only on \(\varepsilon,\delta\). They hold under both access rules. For \(1\le k\le m/2\),
\begin{equation}
 \Sync\asymp\Stag\asymp
 \min\left\{1,\ \base+\sqrt{\frac{\log(m/k)}{L}}\right\}.
 \label{eq:small}
\end{equation}
For \(m/2<k<m\),
\begin{align}
 \Sync &\asymp\min\{1,\ \base+q\min(1,B)\},\label{eq:sync}\\
 \Stag &\asymp\min\{1,\ \base+q\min(1/D,B)\}.\label{eq:stag}
\end{align}
For \(k=m\) both risks are of order \(\min\{1,\base\}\). A random order of task groups fixed before observing responses attains the staggered rates.
\end{theorem}

\begin{corollary}[When the gain diverges]\label{cor:sep}
For \(m/2<k<m\),
\begin{equation}
 \frac{\Sync}{\Stag}\asymp
  1+\frac{\min\{D,q/\base\}}{L}.
 \label{eq:gain}
\end{equation}
Along a sequence of problem sizes, the ratio tends to infinity if and only if \(L=o(D)\) and \(N/(m^4L^2/d^2)\to\infty\).
\end{corollary}
\begin{proof}
If \(L\ge h\), then \(BD\le2\) and both sides of~\eqref{eq:gain} are bounded above and below by positive constants. For \(L<h\), \(B\asymp1/L\). When \(L\ge D\) or \(\base\ge1\), both sides again have constant order. Otherwise the ratio has order
\((\base+q/L)/(\base+q/D)\), which is comparable to the right side. Finally \(q/\base=d\sqrt N/m^2\).
\end{proof}

For example, let \(m=a^4\), \(d=a^3\) and \(L=1\). At \(N=\ceil{m^2dh^2}\), simultaneous and staggered risks are respectively of order \(q\) and \(q/\log h\). Increasing the budget to \(N=m^3\) gives rates \(q\) and \(q/h\). In contrast, if \(d=1\) and \(N=m^3\), then \(D=h\) but \(\base=m^{-1/2}\) dominates \(q=1/m\). Even a fully saturated \(D\) does not guarantee a visible change in the overall rate.

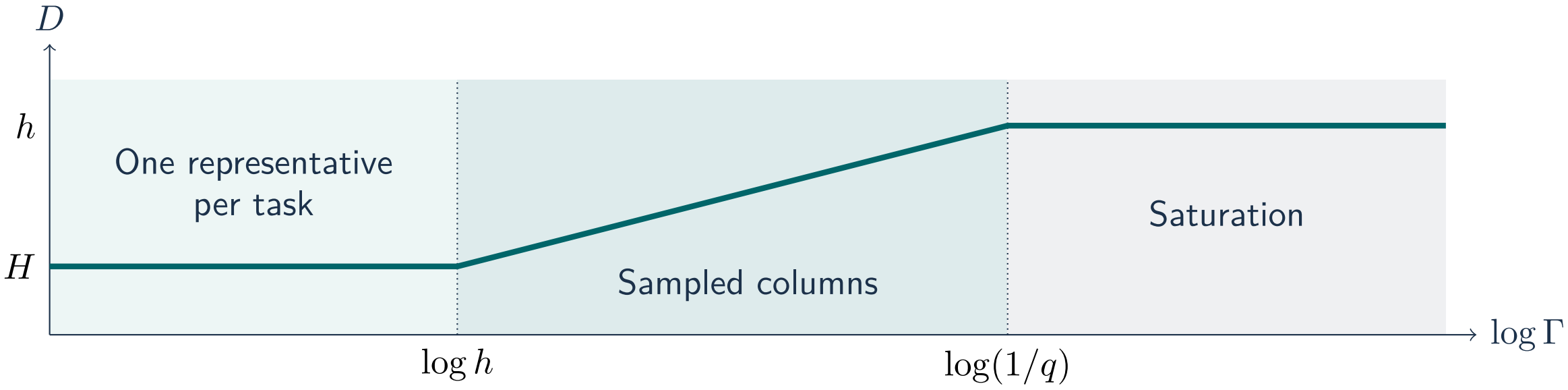
\begin{figure}[!ht]
\centering
\begin{tikzpicture}[x=1cm,y=1cm,font=\small]
\fill[pale] (0,0) rectangle (4.0,2.5);
\fill[teal!13] (4,0) rectangle (9.4,2.5);
\fill[ink!7] (9.4,0) rectangle (13.7,2.5);
\draw[ink,->] (0,0)--(14,0) node[right,font=\small] {$\log\Gamma$};
\draw[ink,->] (0,0)--(0,2.85) node[above] {$D$};
\draw[ink,densely dotted] (4,0)--(4,2.48);
\draw[ink,densely dotted] (9.4,0)--(9.4,2.48);
\draw[teal,line width=1.6pt] (0,.67)--(4,.67)--(9.4,2.05)--(13.7,2.05);
\node[left] at (0,.67) {$H$};
\node[left] at (0,2.05) {$h$};
\node[below] at (4,0) {$\log h$};
\node[below] at (9.4,0) {$\log(1/q)$};
\node[font=\sffamily\small,text=ink] at (2,1.67) {One representative};
\node[font=\sffamily\small,text=ink] at (2,1.26) {per task};
\node[font=\sffamily\small,text=ink] at (6.85,.49) {Sampled columns};
\node[font=\sffamily\small,text=ink] at (11.55,1.19) {Saturation};
\end{tikzpicture}
\caption{The denominator \(D\) as a function of the normalized budget (schematic). The two breakpoints come from~\eqref{eq:scales}. A larger \(D\) affects overall regret only when the cap and the common estimation term leave room for improvement.}
\label{fig:regimes}
\end{figure}

\subsection{The value of accurate column sums}\label{sec:classes}

For \(m/2<k<m\) and \(0\le\beta\le1\), define
\begin{equation}
 D_\beta=\max\left\{H,\frac{\log(1+\beta D)}{\beta}\right\},
 \qquad D_0=D.
 \label{eq:dbeta}
\end{equation}
The quotient at zero is interpreted by continuity.

\begin{theorem}[Uncertain column sums]\label{thm:margins}
The rates in Theorem~\ref{thm:rates} hold on \(\cP_m(\beta)\) with \(D\) replaced by \(D_\beta\), uniformly in the known tolerance \(0\le\beta\le1\). In particular, for long lists,
\begin{equation}
 R^{\mathrm{stag}}_k(\cP_m(\beta))
 \asymp\min\{1,\ \base+q\min(1/D_\beta,B)\}.
 \label{eq:tolerance}
\end{equation}
For \(\mathcal S_m\) the two minimax risks are exactly equal for every \(N,L,k\) and have the simultaneous rate in Theorem~\ref{thm:rates}. Each statement holds separately under full and retained access.
\end{theorem}

This formula separates three sources of information. For \(N=m^3,\ d=m^{3/4},\ L=1\), removing all column constraints gives risk of order \(q\). A fixed positive tolerance gives \(q/H\), while exact margins give \(q/h\). Between these endpoints, \(\beta=h^{-1/2}\) gives \(q/(\sqrt h\,H)\).

To see when precision matters, suppose \(D/H\to\infty\). The ratio \(D_\beta/D\) is bounded away from zero exactly when \(\beta D=O(1)\), since \(\log(1+x)/x\) decreases to zero. Thus a tolerance of order \(1/D\) preserves the full information gain. This threshold is visible in total risk when neither \(\base\) nor the local bound \(B\) masks the change in the commitment term.

\section{Comparison with prior work}\label{sec:related}

\mhead{Asynchronous decisions.}
Xing and Fellouris~\cite[Section 1, Figure 1(c)]{xing} allow a stream to be monitored after its own test ends so that its data can inform other tests. They compare expected decision times under global error constraints. In our problem a commitment changes the set of admissible experiments. Sampling one cell beyond its cap first requires giving up some recommendations in that row. We compare expected regret under the same finite budget for both protocols.

\mhead{Retaining a good action.}
For an excluded set \(E_i=\setm\setminus A_i\), the loss in row \(i\), in units of signal mass, decomposes as
\begin{equation}
 M_i-P_{i,\widehat j_i}
  =\underbrace{M_i-\max_{j\in A_i}P_{ij}}_{\text{loss at commitment}}
    +\underbrace{\max_{j\in A_i}P_{ij}-P_{i,\widehat j_i}}_{\text{loss within the list}}.
 \label{eq:split}
\end{equation}
The expected value of the first term times \(\delta\) is the gap studied in best arm retention. For one task with \(m\) arms, Chen, He and Zhang~\cite[Theorem 3]{bar} give sample complexity of order \(d^3/(m^2r^2)\) for target gap \(r\) in their model. A total budget of \(mL\) for one row can be concentrated on a few arms. In the present model that allocation first requires committing to a list. Zhao et al.~\cite[Theorems 10 and 11]{zhao} study an offline subset lower bound with equal sampling and minimax allocations for sequential halving. Their lower bound considers symmetric selection on two-level Gaussian instances with output size below \(6m/11\). Our largest separation occurs as \(k/m\) tends to one.

\mhead{Multiple tasks.}
Gabillon et al.~\cite{gabillon} define average simple regret for multiple bandits and analyze identification errors. Du et al.~\cite{du} exploit task similarities in collaborative pure exploration. The passive contextual rate of Shahverdikondori et al.~\cite[Section 3.2]{context} specializes to \(m/\sqrt N\) for uniform labels and \(m\) actions in the large-sample regime. A lower bound for unrestricted means does not imply the same bound under two exact margins. Our construction preserves both margins while changing the best action of an individual task.

\mhead{Measurements and recommendations.}
Transductive design separates measurement vectors from possible answers~\cite{fiez}, and fixed-confidence procedures can eliminate answers during sampling~\cite{tirinzoni}. Li and Cheung~\cite{li} impose resource budgets throughout the experiment. Our cap expires when the list becomes binding. The converse also relates to sequential search for rare populations~\cite{malloy}, but here the learner can revisit a column and use measurements from other columns to decide whether to do so.

\section{Where the gain comes from}\label{sec:ideas}

\subsection{The two uses of a committed row}
The second term of~\eqref{eq:split} costs \(O(\base)\) with fresh samples, even if the learner ignores all cross-task structure. The challenge is the first term. For a short list, the learner can run sequential halving until the per-action cap becomes binding, then retain the top empirical actions. A random permutation of favored columns gives a matching lower bound even if the learner is told a row's best action just after the row commits.

For a long list the learner needs to find only \(d\) actions to exclude. We use two ways to borrow information. Both assign independent uniform priorities to tasks before observing any rewards. A small initial group submits marginally uniform random lists. Each subsequent group excludes columns using observations from previous groups.

\mhead{One representative per task.}
Once a task submits, use fresh samples to identify a promising action and estimate its mass. A column with substantial revealed mass might have little remaining mass. The difficulty is that a column with many tiny entries can also look attractive. The first algorithm uses both the count and the estimated mass of the representatives in each column. It uses progressively rarer sets of columns only while enough columns remain to make \(d\) exclusions. This gives a loss of order \(q/H\), using an upper bound on column sums.

\mhead{A random subset of columns.}
With more samples, choose a subset \(U\) of candidate exclusions. Suppose rows have committed independently with probability \(p\), and let \(I_i\) indicate commitment of row \(i\). With exact entries the following identity would hold for each \(j\in U\):
\begin{equation}
 Z^*_j=e^{-\lambda}\prod_i\left[1+I_i\frac{e^{\lambda P_{ij}}-1}{p}\right],
 \qquad
 \E[Z^*_j(1-I_i)]=(1-p)e^{-\lambda P_{ij}} .
 \label{eq:ideal}
\end{equation}
Indeed, expectations of the factors are \(e^{\lambda P_{ij}}\). Their product cancels the leading exponential because the column sums to one. Weighting exclusions by \(Z^*_j\) protects large entries in tasks outside the observed group. With column total \(c_j\), the right side instead picks up \(e^{\lambda(c_j-1)}\). This factor explains the sensitivity of this particular algorithm. Theorem~\ref{thm:margins} shows that sensitivity to the parameter class persists even under optimal policies.

The algorithm in Appendix~\ref{sec:sharing} estimates the factors from fresh observations. At several values of \(\lambda\) it penalizes a column for each earlier representative assigned to it. A comparison between successive values controls the mass of the representatives that remain unseen. The uncertainty interval has width \(2\beta\). For a fixed stage index and large \(\beta D\), the procedure can use order \(\log(1+\beta D)\) levels. Dividing the uncertainty interval among them gives the scale in~\eqref{eq:dbeta}.

\begin{figure}[!ht]
\centering
\begin{tikzpicture}[x=1cm,y=1cm,font=\small]
 \foreach \j/\label in {0/0,1/1,2/2,3/3} {
   \node[font=\sffamily\small,text=ink] at (4.15+2.03*\j,2.2) {Pool \label};
   \node[font=\sffamily\small,text=ink,anchor=east] at (3.0,1.68-.50*\j) {Group \label};
   \foreach \i in {0,1,2,3} {
     \ifnum\i=\j
       \fill[ink!13] (3.18+2.03*\i,1.46-.5*\j) rectangle +(1.94,.44);
       \node[font=\sffamily\scriptsize,text=ink] at (4.15+2.03*\i,1.68-.50*\j) {Exclude $d$};
     \else
       \ifnum\i>\j
       \fill[teal!15] (3.18+2.03*\i,1.46-.5*\j) rectangle +(1.94,.44);
       \node[font=\sffamily\scriptsize,text=teal] at (4.15+2.03*\i,1.68-.50*\j) {Retained};
       \else
       \fill[ink!4] (3.18+2.03*\i,1.46-.5*\j) rectangle +(1.94,.44);
       \fi
     \fi
   }
 }
 \draw[teal,thick,->] (11.55,1.9)--(11.55,-.05);
 \node[text=teal,font=\sffamily\small,anchor=west] at (11.65,.92) {Time};
\end{tikzpicture}
\caption{Disjoint pools, numbered in order of use. Before group 3 submits, all three earlier groups can still sample every action in pool 3. Only the diagonal cells can contain exclusions.}
\label{fig:pools}
\end{figure}
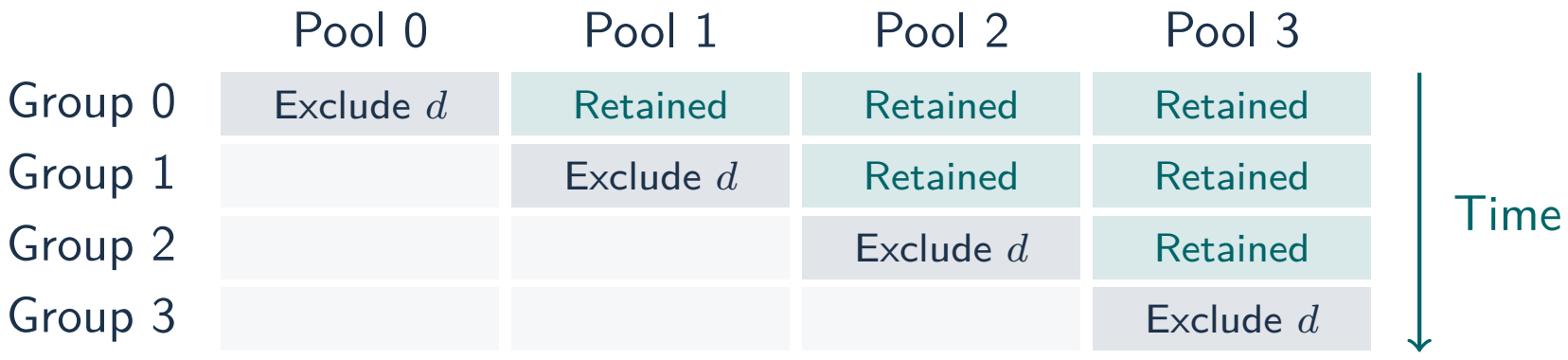

\mhead{Eliminated actions.}
Before sampling, partition a subset of columns into disjoint pools, one per group. Each group excludes only actions in its own pool. Every earlier task has therefore retained every action in the current pool. The learner can sample those actions even under retained access. It selects a representative for the current comparison among actions that were protected from all earlier exclusions. A geometric allocation pays for these comparisons across groups (Figure~\ref{fig:pools}).

\subsection{Why concentrating the budget does not remove the loss}
Consider a putative lower bound based only on a hidden permutation. Revealing the favorite of one task allows the learner to eliminate that column in every other task. A hard family must allow several rows to carry substantial mass in the same column, even when the row and column sums are exact.

We use two hidden row types. An ordinary row can contain a single peak. A filler row can carry several entries that use up column mass. The learner must submit many lists before it can reliably separate the types. A column that appears to have few remaining entries may have a more complex configuration in which there are many ways to place additional peaks in undisclosed rows.

The main issue is selection. A prior probability bound for a typical column gives little control over the columns the learner chooses to sample most often. We compare posterior weights at the first time a column receives \(K_c=\lceil m^2/h^4\rceil\) additional observations. At most \(d\Gamma h^4\) columns can reach that depth. A separate comparison then bounds the number of new locations that can be discovered in these columns before a small fraction of rows has committed. At this second step, moving a peak between two uncommitted rows preserves all committed rows exactly. This argument remains valid if the learner changes its subsequent sampling plan after each observation.

Appendix~\ref{sec:hard} combines these bounds under exact column sums. For uncertain sums, the hard instances in Appendix~\ref{sec:robustproof} have two families of hidden peaks. Changes to the first family initially use the available tolerance. Later changes replace some small filler entries without changing the column total. The second family keeps the learner from locating columns that have run out of these fillers.

\clearpage
\section{A finite example with exact optimal policies}\label{sec:example}

How much can timing matter in a small instance? We solve a finite decision problem with \(m=3\), \(L=1\), \(\varepsilon=1/10\) and \(\delta=7/10\). Let
\[
 P=\tfrac47\Pi+\tfrac37 U ,
\]
where \(\Pi\) is a permutation matrix and \(U\) has all entries \(1/3\). The favored action has conditional target probability \(5/7\). A positive-case response has probability \(3/5\) at the favored action and \(1/5\) elsewhere. The false-positive rate is \(1/10\). The known-matrix rule has power \(60\%\). Appendix~\ref{sec:recursion} gives the exact recursion and the symmetry argument that turns the Bayes value into the minimax value on this family.

\begin{table}[!ht]
\centering
\caption{Optimal detection power on the six-matrix family. Entries are rounded from exact fractions. Both protocols are solved under both access rules.}
\label{tab:exact}
\small
\begin{tabular}{@{}ccrrrr@{}}
\toprule
 & & \multicolumn{2}{c}{Full access (\%)} & \multicolumn{2}{c}{Retained access (\%)}\\
\cmidrule(lr){3-4}\cmidrule(lr){5-6}
Cases \(N\) & Size \(k\) & Simultaneous & Staggered & Simultaneous & Staggered\\
\midrule
3&1&41.5190&41.5980&41.5190&41.5190\\
3&2&41.6533&41.6533&41.6533&41.6533\\
5&1&43.7716&43.9842&43.7716&43.8906\\
5&2&44.3689&44.3840&44.3682&44.3755\\
6&1&44.6566&44.9957&44.6566&44.8818\\
6&2&45.4806&45.5134&45.4785&45.5121\\
6&3&45.5613&45.5613&45.5613&45.5613\\
\bottomrule
\end{tabular}
\end{table}

Under full access the difference at \(N=3,\ k=1\) comes entirely from cases in which all three labels coincide, an event of probability \(1/9\). Conditional on these counts, the two optimal powers are \(29/75\) and \(443/1125\), respectively. For the other histograms the optimal powers coincide. To see the mechanism, suppose two different actions in the observed row have both failed. Posterior odds for its three possible favorites are \(1:1:2\), favoring the untried action. The learner can commit that row to the untried action and probe one failed action again. The last sample can change the optimal choices in the two rows without observations. A simultaneous policy must lock those rows as well before it can repeat the probe.

Under retained access that repeat is infeasible. At three visits the optimal gain vanishes. At six visits and \(k=1\), staggering improves power under both rules, by \(0.3391\) percentage points with full access and \(0.2252\) points with retained access. Equal minimax orders permit such finite differences.

\section{Discussion}
Our comparison distinguishes the value of extra measurements from the value of being able to measure an excluded action. Earlier tasks can supply information for later decisions even when their excluded actions become inaccessible. The upper bound achieves this by protecting future measurement pools in advance.

The column constraint determines how far that information travels. The bound in~\eqref{eq:tolerance} measures the cost of uncertainty in that constraint for a fixed observation channel. It would be useful to establish the corresponding rate for unknown channel parameters and for tasks that must be processed immediately in arrival order.

\mhead{Use of AI tools.}
The author used OpenAI Codex to assist with mathematical derivations, proof checking, numerical verification, and manuscript preparation.

\clearpage
\appendix

\section{What a common deadline permits}\label{sec:local}

\subsection{The common estimation term}
\begin{lemma}\label{lem:base}
Even if all actions remain available, the minimax risk is at least \(c\min\{1,\base\}\). Given any lists obtained on a separate sample, selecting a final action costs \(O(\base)\) in expected average regret using a fixed fraction of the cases.
\end{lemma}
\begin{proof}
Throughout the proofs, \(c,C\) denote positive constants that may change between displays. We write \(\kl\) for binary relative entropy in nats and \(\KL\) for relative entropy of general experiments.

For the lower bound let \(r=\lfloor m/2\rfloor\). Choose uniformly an injection \(i\mapsto V_i\) from the first \(r\) tasks to \(\setm\), with image \(S\). For \(0<\tau\le1/4\), take
\[
 P_{ij}=
 \begin{cases}
 (1-\tau)/m+\tau\ind\{j=V_i\}, & i\le r,\\[2pt]
 1/m+\tau(r/m-\ind\{j\in S\})/(m-r),&i>r.
 \end{cases}
\]
All entries are nonnegative and both margins are one. Fix a first-group row \(i\) and reveal all other first-group choices. The remaining index is uniform on a set of size \(u=m-r+1\). Let \(Q_v\) be the training law for index \(v\). For a reference \(Q_0\), average the \(u\) matrices and use that single matrix to generate all data.

At a fixed queried column the squared change of the response mean in row \(i\), averaged over \(v\), is at most \(\delta^2\tau^2/u\). The change in each of the last \(m-r\) rows is the opposite change divided by \(m-r\). Other rows are unchanged. All these means are bounded away from zero and one by channel-dependent constants. The chain rule for adaptive sampling (see also~\cite[Lemma 1]{kl}) and
\(\kl(a\Vert b)\le (a-b)^2/[b(1-b)]\) give
\[
 \frac1u\sum_v\KL(Q_0\Vert Q_v)
 \le C\frac{N\tau^2}{mu}\left(1+\frac1{m-r}\right).
\]
Indeed, under the common reference the action at a given history is independent of \(v\). Conditional on the task labels, charge at most the available count in each row and then use its expectation \(N/m\). This also covers adaptive reordering. By Pinsker's inequality and Jensen's inequality, the average probability of identifying \(V_i\) is at most \(1/u+C\tau\sqrt N/m\). Take \(\tau=c\min(1,\base)\) with \(c\) sufficiently small. Missing \(V_i\) costs \(\delta\tau\) and \(r/m\) is bounded below.

For the upper bound, the following convention applies throughout the paper. Take \(C_0\ge 128\). If \(N<C_0m^2\), the trivial loss bound suffices with a larger constant. Otherwise reserve \(t=\floor{N/(2m)}\) visits per row. By the binomial lower tail, the probability some row has fewer than \(t\) visits is at most \(m\exp(-N/(8m))=O(\base)\). Detect a shortage from the labels alone and use arbitrary feasible decisions on that event. On the remaining event split the visits into independent blocks as needed, before inspecting responses.

With \(T\) observations on \(l\) actions, a geometric halving rule has expected simple regret \(O(\sqrt{l/T})\). For \(T\ge12l\) and \(l>1\), in round \(a=0,1,\ldots\) give each survivor
\[
 n_a=\floor{\frac{T}{6l}(4/3)^a}
\]
fresh observations. Retain the top half by that round's empirical means, rounding up. There are at most \(2l/2^a\) survivors at each nonterminal round, so the budget suffices. A drop exceeding \(x\) in the best true mean requires either an underestimate by \(x/2\) of a true best survivor or an overestimate by \(x/2\) for at least half the survivors. Conditional Hoeffding bounds and Markov's inequality for the number of overestimates give probability at most \(3\exp(-n_a x^2/2)\). Integration and summation over rounds prove the claim. Smaller budgets use the trivial bound, and a singleton requires no samples. Apply the rule inside each list with a constant fraction of \(t\). With \(k=m\) submit all lists immediately and use this rule on all actions, proving the full-list claim.
\end{proof}

\subsection{Short lists}
Use half the visits in a row for screening. Set \(s=\max(1,\floor{L/8})\). In the preceding halving rule, stop before any new round if at most \(k\) survive. Otherwise, at the first round with \(n_a\ge s\), use exactly \(s\) fresh samples per survivor and retain the best \(k\) empirical means. If necessary, pad the final list arbitrarily. Before this last round the sum of sample sizes per arm is less than \(4s\) by the geometric sum. Thus the cap holds when \(L\ge8\). For \(L<8\) the cutoff is immediate. If the ordinary rounds already reach \(k\), the same bound on earlier samples applies.

A loss greater than \(x\) at the cutoff requires a best surviving arm to be underestimated by at least \(x/2\) or at least \(k\) arms to be overestimated by that amount. Its probability is at most \((1+m/k)\exp(-sx^2/2)\). Integrating the minimum of this quantity and one gives \(O(\sqrt{\log(m/k)/L})\) for \(k\le m/2\). The previous rounds and the independent final choice cost \(O(\base)\). All rows can submit simultaneously.

\mhead{A lower bound that allows staggered decisions.}
For a uniform permutation \(\Pi\) set
\begin{equation}
 P_{ij}=(1-\tau)/m+\tau\ind\{j=\Pi(i)\},\qquad 0<\tau\le1/4 .
 \label{eq:permutation}
\end{equation}
Give the learner \(L\) observations from every cell before any commitment. Each time a list is submitted, reveal the corresponding permutation value. The remaining observations in that row can now be simulated without additional information about \(\Pi\). This strengthens the learner. The mutual information in the initial table is at most \(CmL\tau^2\), by comparison to the law with the common low mean in all cells. Only \(m\) cells differ.

At the \(a\)-th disclosure, \(u=m-a+1\) columns remain. Given the history just before disclosure, the row is specified. Let \(s_a\) be its conditional list success probability. The entropy deficit from \(\log u\) is at least \(\kl(s_a\Vert k/u)\) if \(s_a>k/u\) and \(k<u\), and at least zero otherwise. This is data processing against the uniform law on the remaining columns. To check the information accounting, let \(Y\) be the initial table and \(U_0\) the independent seed, including the labels and all coins used for simulation. Let \(V_a\) be the column disclosed at step \(a\). Given \(Y,U_0,V_1,\ldots,V_{a-1}\), the next submitted row is determined. Conversely, the whole sequence of disclosures together with \(Y,U_0\) determines \(\Pi\). Writing \(\mathrm{Ent}\) for entropy, the expected deficits sum to
\[
 \sum_{a=1}^m \big[\log(m-a+1)-\mathrm{Ent}(V_a\mid Y,U_0,V_1,\ldots,V_{a-1})\big]
 =\log(m!)-\mathrm{Ent}(\Pi\mid Y,U_0)=I(\Pi;Y).
\]
The data-dependent order of the rows therefore incurs no separate information charge.

For the first \(\floor{m/4}\) steps, \(k/u\le z:=4k/(3m)\le2/3\). The function equal to \(\kl(s\Vert z)\) for \(s>z\) and zero otherwise is convex in \(s\). If their average success probability exceeds \(0.9\), Jensen's inequality gives an average deficit of at least
\[
 .9\log(m/k)-.9\log(4/3)-H_2(.9)\ \ge\ .05\log(m/k),
\]
where \(H_2\) is binary entropy in nats. The inequality is tightest at \(m/k=2\). Choosing \(\tau=c\min\{1,\sqrt{\log(m/k)/L}\}\) with small \(c\) contradicts the information bound. Thus a constant fraction of rows lose the unique best arm. This proves~\eqref{eq:small} together with Lemma~\ref{lem:base}.

\subsection{Long lists at a common deadline}
\begin{lemma}\label{lem:local}
For \(m/2<k<m\), the empirical top \(k\) with \(l\ge1\) samples per cell and independent uniform tie breaking has expected loss at commitment at most
\(Cq(1/l+1/\sqrt{lh})\) per row. Uniform omission alone costs at most \(q\).
\end{lemma}
\begin{proof}
Fix a best arm of mean \(M\), and let \(X\) denote the loss in response mean when retaining the list. The short-list tail argument gives \(\Prb(X>x)\le 3 e^{-l x^2/2}\), enough for bounded \(h\). Assume \(h\) is large. If \(X>x\) is possible, at least \(k\) arms have mean at most \(M-x\). At most \(m/4\) have mean above \(\varepsilon+4\delta/m\). Fix \(s=\floor{m/2}\) competitors of mean at most
\(b=\min(M-x,\varepsilon+4\delta/m)\). This choice depends only on the means and \(x\).

For the best arm to be excluded, its count \(Y\) must rank among the bottom \(d\) within these \(s+1\) arms. Raising all competitor means to \(b\) can only increase this event. If the best mean is also set to \(b\), the event has probability \(d/(s+1)\le 2q\). There exists a threshold
\[
 u=lb-c_0\min(l,\sqrt{lh})
 \quad\text{with}\quad
 \Prb_{\Bin(l,b)}(Y\le u)\ge e^{-h/2}
\]
for all sufficiently large \(h\), with the convention that we use \(u=0\) for \(l\le c_1 h\). Indeed \(b\in[\varepsilon,3/4]\). For sufficiently small \(c_1>0\), \((1-b)^l\ge e^{-h/2}\) in the latter case. Otherwise tilt to \(b'=b-2c_0\min(1,\sqrt{h/l})\). For small fixed \(c_0\), \(b'\ge b/2\), the event has probability at least \(1/2\) by Chebyshev's inequality for large \(h\), and \(l\kl(b'\Vert b)\le h/8\). Binary data processing gives the claimed probability.

On \(Y\le u\), the likelihood ratio from \(b\) to \(M\) is bounded by \(\exp[-c x\min(l,\sqrt{lh})]\). For \(u=0\) use the probability of all failures. Otherwise the log ratio equals
\[
 -l\kl(b\Vert M)+(Y-lb)\log\frac{M(1-b)}{b(1-M)}.
\]
The log odds difference is at least \(4(M-b)\), with the endpoint \(M=1\) taken by continuity. On \(Y>u\) exclusion requires fewer than \(d\) competitors at or below \(u\). Their expected count is at least \(s e^{-h/2}\), much larger than \(d\), so the probability is at most \(\exp(-c/\sqrt q)\) by a binomial lower tail and \(m\ge1/q\). Combining this bound with the crude tail by geometric averaging gives
\[
 \Prb(X>x)\le 2q e^{-c x\min(l,\sqrt{lh})}
             +C e^{-c/\sqrt q}e^{-l x^2/4}.
\]
Integration proves the lemma.
\end{proof}

Use \(l=\min(L,\floor{t/(2m)})\) and reserve the remaining visits for final selection. The truncation of \(L\) adds \(O(\base)\), since \(t\gtrsim m\). This proves the upper bound in~\eqref{eq:sync}.

\mhead{A transposition lower bound.}
Use~\eqref{eq:permutation} with \(\tau=c\min(1,B)\) and give the entire pre-commitment table of \(L\) samples per cell. Fix a row \(i\), and choose a uniform row \(g\) independently of the permutation and the data. Under the original experiment the list of \(i\) omits \(\Pi(g)\) with probability at least \(q\). In a second experiment swap the permutation values of rows \(i,g\) before generating data. The swapped permutation is uniform and now \(\Pi(g)\) is the best column of \(i\).

Conditional on the original permutation and \(g\), at most four cells change. Their parameters stay in a compact subinterval of \((0,1)\). For \(L\le h\), the log likelihood ratio has absolute value at most \(CL\tau=O(1)\). For \(L>h\), all four counts lie within \(3\sqrt{Lh}\) of their original expectations except with probability at most \(8e^{-18h}<q/2\). On this event the absolute log ratio is at most \(C(L\tau^2+\tau\sqrt{Lh})=O(1)\) by the same binomial identity. The joint probability of omission in the second experiment is therefore at least \(c' q\). Any post-commitment data leave that omission in force. Averaging over rows and invoking Lemma~\ref{lem:base} proves~\eqref{eq:sync}.

\section{Staggered upper bounds with retained access}\label{sec:sharing}

We prove both upper bounds for long lists using only actions in the submitted lists. Both procedures below defer sampling in each row until it submits. Each bound uses the visit convention of Lemma~\ref{lem:base}. Reserve half of \(t\) for a fresh final choice within each list. All screening calculations below are in signal mass units, with the factor \(\delta\) absorbed in the constants.

\subsection{A common schedule}\label{sec:schedule}
Choose a scale \(s\ge2\) and let \(R=\ceil{\log_2 s}\). Before any observations, draw independent uniform row priorities \(V_i\in[0,1]\) and an independent uniform permutation of the columns. From this permutation take \(R+1\) disjoint pools \(U_0,U_R,\ldots,U_1\) of a common size \(u\ge d\), specified below. A pool contains the only columns its group is allowed to exclude.

\begin{enumerate}
\setlength{\itemsep}{2pt}
\item Rows of priority at most \(2^{-R}\) submit lists excluding a uniform \(d\)-subset of \(U_0\). Marginally each column is omitted with probability \(d/m\), giving average loss at most \(q/s\).
\item For \(r=R,\ldots,1\), put \(p=2^{-r}\). From rows with \(V_i\le p\), obtain a new batch of observations and compute \(d\) exclusions in \(U_r\). These exclusions apply to all rows with \(p<V_i\le2p\), which now submit.
\item After every list is binding, use the independent final block to select one retained action per row.
\end{enumerate}
No earlier list excludes a member of \(U_r\). More generally, it retains the set
\[
 V^{(r)}=\setm\setminus\bigcup_{a\ne r}U_a,
\]
where the union includes \(U_0\). The second procedure will use this larger protected set. Every group and pool is chosen before any response. Every actual choice of exclusions can depend on the responses collected so far.

\mhead{Stagewise accounting.}
For a given stage, let \(V\) be either \(U_r\) or \(V^{(r)}\). In each old row choose a representative \(j_i\in V\) by halving on \(V\). Write \(x_i=P_{i,j_i}\) and \(M_i^V=\max_{j\in V}P_{ij}\). For analysis, generate the potential representative and all other stage samples for every row independently of its priority. Only old rows are queried. For any set \(E\subseteq U_r\) of \(d\) exclusions,
\begin{equation}
 M_i-\max_{j\notin E}P_{ij}\le M_i^V-x_i+x_i\ind\{j_i\in E\}.
 \label{eq:protected}
\end{equation}
If any maximizer is outside \(V\), the left side vanishes. Otherwise \(M_i=M_i^V\).

The rule uses only the pools, the indicators \(I_i=\ind\{V_i\le p\}\), this stage's old-row observations and independent coins. In particular it ignores the earlier exclusions when generating its samples. Given the indicators, pools and potential samples of this stage, each remaining row enters the new group with probability \(p/(1-p)\). This statement does not condition on the full priority vector. The approximation term in~\eqref{eq:protected} contributes \(p m^{-1}\sum_i \E(M_i^V-x_i)\). For the second term the conditional cost, given also \(E\), is
\begin{equation}
 \frac{p}{(1-p)m}\sum_{j\in E} U_j^{\rm rem},
 \qquad U_j^{\rm rem}=\sum_{i:j_i=j}(1-I_i)x_i\le 2 .
 \label{eq:stagecost}
\end{equation}
The last inequality holds throughout \(\cP_m(\beta)\) for \(0\le\beta\le1\).

\subsection{One representative per old task and stage}
\begin{lemma}\label{lem:rep}
The staggered risk on \(\cP_m(\beta)\) is \(O(\base+q/H)\) uniformly over \(0\le\beta\le1\).
\end{lemma}
\begin{proof}
Take \(s=H\), \(u=\floor{m/(R+1)}\) and \(V=U_r\). Uniform exclusion suffices for bounded \(H\). At each stage give each old row two fresh blocks of size \(\floor{t/(4R)}\). Use the first to select the representative and the second to estimate \(x_i\) by \(y_i\), the sample mean minus \(\varepsilon\), divided by \(\delta\) and clipped to \([0,1]\). The total per row is at most \(t/2\). Since \(uR\le m\), Lemma~\ref{lem:base} and the conditional variance bound give
\begin{equation}
 \E[M_i^V-x_i+|x_i-y_i|\mid\text{pools}]\lesssim\base.
 \label{eq:representative}
\end{equation}

\mhead{A deterministic array with random exposure.}
Condition on the pools and potential representatives and estimates. For the level test only, row \(i\) assigns one item of true mass \(x_i/2\) and estimated mass \(y_i/2\) to column \(j_i\). The true mass in each column is at most one. Write \(C_j,Y_j\) for the count and estimated mass of revealed items, \(\widetilde U_j=U_j^{\rm rem}/2\) for the unrevealed true mass, and \(e_j=\sum_{i:j_i=j}|y_i-x_i|/2\).

For an integer \(J\ge2\), put \(\eta=1/J\), \(b_0=\ceil{2m/u}\), \(a_0=1/2\). Define
\[
 b_{\ell+1}=\ceil{\frac{8}{p}\left(b_\ell+\log\frac1{\eta a_\ell}\right)},
 \quad a_{\ell+1}=\eta a_\ell p^{b_{\ell+1}},\quad
 A_\ell=\{j\in U_r:C_j\le b_\ell,\ Y_j\ge\ell\eta\}.
\]
Choose the largest \(\ell\in\{0,\ldots,J\}\) with \(|A_\ell|\ge a_\ell u\). Level zero always qualifies because at most \(m\) items are assigned to \(u\) columns. Assuming \(a_J\ge d/u\), exclude a uniform \(d\)-subset of \(A_\ell\).

We claim that except with probability \(2J\exp(-c\eta a_Ju)\),
\begin{equation}
 \sum_{j\in A_\ell}\widetilde U_j\le5\eta |A_\ell|+\sum_{j\in A_\ell}e_j .
 \label{eq:level}
\end{equation}
For \(\ell=J\), \(Y_j\ge1\) gives \(\widetilde U_j\le e_j\). For each \(\ell<J\), consider two exceptional classes of columns.
First, a column with more than \(b_{\ell+1}\) items has probability at most
\(\exp(-pb_{\ell+1}/8)\le\eta a_\ell\) of satisfying \(C_j\le b_\ell\).
The columns use disjoint sets of rows. By a Chernoff bound, at most \(2\eta a_\ell u\) such columns qualify except with probability \(\exp(-c\eta a_\ell u)\).
Second, consider columns with at most \(b_{\ell+1}\) items and total estimated mass at least \((\ell+1)\eta\). If there are more than \(2\eta a_\ell u\) such columns, exposing every item of a column puts it in \(A_{\ell+1}\) with probability at least \(p^{b_{\ell+1}}\). Independence gives \(|A_{\ell+1}|\ge a_{\ell+1}u\) except with probability \(\exp(-c a_{\ell+1}u)\). Then \(\ell\) cannot be selected. On the simultaneous good event both exceptional classes together contribute at most \(4\eta|A_\ell|\) at the selected level. Each remaining column has unseen estimated mass at most \(\eta\), proving~\eqref{eq:level}.

\mhead{Setting the depth.}
Take \(J=\floor{c_0 H/(1+r)}\) at stage \(p=2^{-r}\), with \(c_0>0\) sufficiently small. For large \(H\), \(J\ge2\) at all stages. Indeed, if
\(v_\ell=b_\ell+\log(1/a_\ell)+\log J+1\), the recursion gives
\(v_{\ell+1}\le C(1+r)2^r v_\ell\). Hence
\[
 \log v_J\le \log(C(R+\log J+1))+C'J(1+r)\le H/2.
\]
Here \(v_0=O(R+\log J+1)\) and \(R=O(1+\log H)\). Thus \(a_J\ge\sqrt q\) and, for large \(H\), \(d/u\le 2(R+1)q\le\sqrt q\). Since \(m\ge1/q\), the failure probabilities sum to \(O(q/H)\).

\mhead{Charging the loss.}
Let \(E\) be the chosen \(d\)-subset. On the event in~\eqref{eq:level}, restoring the original mass scale gives
\[
 \frac{p}{1-p}\frac{d}{m|A_\ell|}\sum_{j\in A_\ell}2\widetilde U_j
 \le Cpq/J+\frac{2p}{m}\sum_i |x_i-y_i|.
\]
By~\eqref{eq:stagecost}, this is an upper bound on the conditional expected loss from omitted representatives in this group. The estimation and approximation errors in~\eqref{eq:representative} contribute \(O(p\base)\) per stage. The failure event costs at most one unit of mass. The result follows from \(\sum_{r\ge1}2^{-r}(1+r)<\infty\) and independent final selection.
\end{proof}

\subsection{Multiscale exclusion with uncertain column sums}\label{sec:multi}
Define the continuous function
\[
 \nu=\begin{cases}\beta/\log(1+\beta D), &\beta>0,\\
 1/D,&\beta=0.\end{cases}
 \qquad\text{Then}\qquad 1/D_\beta=\min(1/H,\nu).
\]
\begin{lemma}\label{lem:exp}
If \(D>H\), retained access suffices to attain staggered risk \(O(\base+q\nu)\) on \(\cP_m(\beta)\), with constants uniform in \(\beta\in[0,1]\).
\end{lemma}
\begin{proof}
Take \(s=D\). For bounded \(D\) use uniform omissions. Otherwise \(D\le 1+\log\Gamma\) and we use the schedule of Appendix~\ref{sec:schedule} with
\[
 u=\ceil{d e^{D/4}},\qquad q'=d/u,\qquad V=V^{(r)} .
\]
Since \(d/m=e^{1-h}\) and \(D\le h\), for large \(D\) the pools occupy at most \(m/4\) columns. In particular \(|V|\ge3m/4\).

\mhead{Samples.}
At each stage an old row uses \(\floor{t\sqrt p/32}\) fresh cases for halving on \(V\). It takes another \(n=\ceil{C_1 m D^2}\) fresh samples per column of \(U_r\), independently of the halving samples. These actions are all retained. The first blocks cost at most \(t/8\) per row since \(\sum_r\sqrt p<3\). The ratio of \(R\,u\,n\) to \(N/m\) is at most
\[
 C D^2(1+\log D)e^{D/4}/\Gamma=o(1).
\]
Thus the two operations fit into half of \(t\) when \(D\) is sufficiently large. The expected representative error in~\eqref{eq:protected} is \(O(\base p^{-1/4})\) per row and costs \(O(\base)\) in aggregate since \(\sum_r p^{3/4}<\infty\).

\mhead{A single stage.}
Condition first on the other pools and the potential halving samples of this stage on \(V\). These give the representatives and carry no information about which columns of \(V\) will be in \(U_r\). Do not condition on previous lists or samples from other stages. Then \(U_r\) is a uniform \(u\)-subset of \(V\). For \(j\in V\) define
\[
 a_j=\sum_iP_{ij}-1,\qquad
 n_j=\#\{i:j_i=j\},\qquad C_j=\sum_{i:j_i=j}I_i .
\]
The rule needs only \(C_j\) among these three quantities. Since \(\sum_{j\in V}n_j=m\), at least half of \(V\) has \(n_j\le4\). By the hypergeometric variance bound, at least \(u/4\) such columns occur in \(U_r\) except with probability \(O(1/u)\). For the moment estimates below condition also on \(U_r\), leaving the independent row indicators and measurement blocks random.

\mhead{Choice of levels.}
Write
\[
 c_p=\log(2/p),\qquad K_p=2c_p/p,\qquad
 \eta_p=1024(1+r)\nu/\sqrt p .
\]
If \(\eta_p>1\), use uniform exclusions in \(U_r\), at expected stage cost \(O(pq)\) for the second term in~\eqref{eq:protected} by~\eqref{eq:stagecost}. Otherwise, use levels \(\ell=0,\ldots,J\) with
\begin{equation}
 J=\floor{2\beta/\eta_p},\qquad
 z_\ell=-\beta+(\ell-1)\eta_p,\qquad
 \lambda_\ell=K_p^\ell\frac{\sqrt p}{128\nu}.
 \label{eq:levels}
\end{equation}
The final offset satisfies \(0\le\beta-z_J\le2\eta_p\), including when \(J=0\). Two bounds determine the choice of constants:
\[
 \lambda_0\eta_p=8(1+r)\ge4c_p,\qquad
 \lambda_J\le\sqrt p\,D/128.
\]
Indeed, \(\log K_p\le 2c_p\) and \(J\log K_p\le\frac12\log(1+\beta D)\). The last inequality for \(\lambda_J\) follows from \(\sqrt{1+x}\log(1+x)\le x\) for \(x\ge0\), using continuity at zero. Also \(J=O(1+\log D)\).

\mhead{The exclusion rule.}
At level \(\ell\), abbreviate \(\lambda=\lambda_\ell\). For an old row, let \(\overline W_{ij}\) be its measurement mean in the pool. Use the same batch at every level. Put
\begin{align}
 T_{ij}&=\exp\left(\lambda\frac{\overline W_{ij}-\varepsilon}{\delta}\right),
 &G_{ij}&=\max(1-p,T_{ij}),&
 X_{ij}&=1+I_i(G_{ij}-1)/p,\nonumber\\
 W_{\ell j}&=e^{-\lambda(1+z_\ell)-c_p C_j}\prod_iX_{ij},
 &\bar W_{\ell j}&=\min\{W_{\ell j},1/(16q')\},&
 S_\ell&=u^{-1}\sum_{j\in U_r}\bar W_{\ell j}.
 \label{eq:weights}
\end{align}
Absent rows contribute one. The rule uses the last level with \(S_\ell\ge1/8\), falling back to uniform omissions if none qualifies. At a qualifying level choose \(d\) exclusions with marginal probabilities
\(\pi_j=d\bar W_{\ell j}/(uS_\ell)\le\min(1/2,8q'W_{\ell j})\).
Lay intervals of lengths \(\pi_j\) consecutively on \([0,d)\). Select those containing a uniform offset in \([0,1)\) or one of its integer translates in \([0,d)\). This produces exactly \(d\) distinct exclusions.

\mhead{Why consecutive levels control the unobserved mass.}
Write \(f_{ij}=\E T_{ij}\), \(g_{ij}=\E G_{ij}\), and
\(v=\exp(\lambda^2/(2n\delta^2))-1\). Jensen's inequality and Hoeffding's lemma give
\[
 e^{\lambda P_{ij}}\le f_{ij}\le e^{\lambda P_{ij}}(1+v),
 \qquad \Var(T_{ij})\le v f_{ij}^2 .
\]
Take \(C_1\) sufficiently large that \(mv/p\le\xi=.01\) at all levels. Since \(f=f_{ij}\ge1\), we have
\((1-p-T_{ij})_+\le(T_{ij}-f)^2/(f-1+p)\) and \(f-1+p\ge pf\). Hence
\begin{equation}
 e^{\lambda P_{ij}}\le g_{ij}=\E X_{ij}\le e^{\lambda P_{ij}+2v/p}.
 \label{eq:singlefactor}
\end{equation}
For a row with representative \(j_i=j\), put \(\tau=e^{-c_p}=p/2\). Its contributions satisfy
\begin{align*}
 \E[X_{ij}\tau^{I_i}]&=1-p+\tau(g_{ij}-1+p)\ \ge\ \tau e^{\lambda x_i},\\
 \E[X_{ij}\tau^{I_i}e^{\lambda(1-I_i)x_i}]
 &=(1-p)e^{\lambda x_i}+\tau(g_{ij}-1+p)
 \ \le\ (1-p/2)e^{\lambda x_i+2v/p}.
\end{align*}
Multiplying across rows and writing \(\mu_{\ell j}^W=\E W_{\ell j}\) gives
\begin{align}
 \mu_{\ell j}^W &\ge \exp\{\lambda_\ell(a_j-z_\ell)-c_p n_j\},\nonumber\\
 \E[W_{\ell j}e^{\lambda_\ell U_j^{\rm rem}}]
 &\le\exp\{2\xi+\lambda_\ell(a_j-z_\ell)-pn_j/2\}.
 \label{eq:twomom}
\end{align}
Because \(c_p/K_p=p/2\), the unknown count and column deviation combine into the next level's mean:
\begin{equation}
 \E[W_{\ell j}e^{\lambda_\ell U_j^{\rm rem}}]
 \le e^{2\xi+\lambda_\ell\eta_p}
       (\mu_{\ell+1,j}^W)^{1/K_p}\qquad(\ell<J).
 \label{eq:adjacent}
\end{equation}
At level \(J\) the right side of~\eqref{eq:twomom} is at most \(e^{2\xi+2\lambda_J\eta_p}\). At level zero \(\mu_{0j}^W\ge1\) whenever \(n_j\le4\). This is the reason for the initial offset.

\mhead{Concentration with shared row indicators.}
Let \(\mu_\ell^W=u^{-1}\sum_{j\in U_r}\mu_{\ell j}^W\). We show that, including the pool sampling, with probability \(1-O(1/D)\),
\begin{equation}
 \mu_0^W\ge1/4,\qquad
 \max_{\ell\le J}|S_\ell-\mu_\ell^W|\le1/16 .
 \label{eq:alllevels}
\end{equation}
The first statement follows from the pool count above. For the second, dropping the count penalty increases the second moment. Put \(A=(1-p)/p\). Replacing a negative switched factor by zero decreases its square, so
\[
 \E X_{ij}^2\le f_{ij}^2
   \big[1+A(1-1/f_{ij})^2+v/p\big].
\]
Since \(\sum_i (1-1/f_{ij})\le2\lambda+mv\), \(a_j-z_\ell\le3\) and \(\log(1+y^2)\le2y\) for \(y\ge0\),
\[
 \E W_{\ell j}^2\le
 \exp(10\lambda/\sqrt p+5\xi)\le e^{D/8}=:K_* .
\]

For two columns the row indicators are shared. Write
\(g^*_{ij}=\E[X_{ij}\tau^{I_i\ind\{j_i=j\}}]\) and \(b_{ij}=1-1/g^*_{ij}\).
For \(j\ne l\), independence of the two samples conditional on the switch gives
\[
 x=\frac{\E[W_{\ell j}W_{\ell l}]}{\mu_{\ell j}^W\mu_{\ell l}^W}
        =\prod_i(1+A b_{ij}b_{il}).
\]
Here \(|b_{ij}|\le1\) since \(g^*_{ij}\ge1-p\). A representative can make \(b_{ij}\) negative. If \(x\le1\) the covariance is nonpositive. Otherwise \(x-1\le x\log x\le x A\sum_i |b_{ij} b_{il}|\). By Cauchy--Schwarz the covariance is at most \(K_* A\sum_i |b_{ij} b_{il}|\).

For nonrepresentative cells \(0\le b_{ij}\le\lambda P_{ij}+2v/p\). Put \(b_i'=\sum_{j\in U_r:j\ne j_i}|b_{ij}|\). Then \(b_i'\le\lambda+2\xi\) and \(\sum_i b_i'\le u(2\lambda+2\xi)\). Each row has at most one representative, so
\[
 \sum_i\sum_{\substack{j,l\in U_r\\j\ne l}}|b_{ij}b_{il}|
 \le\sum_i\big[(b_i')^2+2b_i'\big]
 \le u(\lambda+2\xi+2)(2\lambda+2\xi).
\]
The variance of the average unclipped weight is thus \(O(K_*D^2/u)\), using \(p\ge1/(2D)\). Clipping removes expected average mass at most \(16q'K_*\). Chebyshev's and Markov's inequalities and a union bound over levels prove~\eqref{eq:alllevels}, since \(1/u\le q'\le e^{-D/4}\). No independence between levels is required.

\mhead{Loss at the selected level.}
On~\eqref{eq:alllevels}, level zero qualifies. If the selected level is \(\ell<J\), the next level has \(\mu_{\ell+1}^W<1\). Conditional on the pool and representatives, the set of indices satisfying this last inequality is deterministic. Include \(J\) in this set. For each such index, concavity in~\eqref{eq:adjacent} and the terminal estimate give
\[
 \frac1u\sum_{j\in U_r}\E[W_{\ell j}e^{\lambda_\ell U_j^{\rm rem}}]
       \le e^{2\xi+2\lambda_\ell\eta_p}.
\]
Consequently
\[
 \frac1u\sum_{j\in U_r}\E[W_{\ell j}(U_j^{\rm rem}-2\eta_p)_+]
 \le e^{2\xi}/(e\lambda_\ell).
\]
For the first \(2\eta_p\) units of mass use \(\sum\pi_j=d\). For the excess use \(\pi_j\le8q'W_{\ell j}\), drop the selection indicator and sum over the deterministic index set. Since \(\sum_\ell1/\lambda_\ell\le2/\lambda_0\lesssim\eta_p\), the expected excluded mass on the good event is \(O(d\eta_p)\). On the bad event use \(U_j^{\rm rem}\le2\). Equation~\eqref{eq:stagecost} now gives a stage cost of \(O(pq(\eta_p+1/D))\). This also covers the uniform rule when \(\eta_p>1\).

Sum over stages using \(\sum_{r\ge1}(1+r)2^{-r/2}<\infty\). The initial group costs at most \(q/D\), and the approximation errors and final selection cost \(O(\base)\). This proves the lemma.
\end{proof}

Choosing the smallest applicable bound from Lemmas~\ref{lem:local}, \ref{lem:rep} and~\ref{lem:exp} gives the upper bounds of both theorems. Each construction respects retained access and hence also full access. All lower bounds below allow full access.

\section{The staggered lower bound with exact column sums}\label{sec:hard}

We now allow full access and prove the lower bound in~\eqref{eq:stag}. It suffices, by Lemma~\ref{lem:base}, to obtain
\begin{equation}
 \Stag\gtrsim q\min(1/D,B).
 \label{eq:target}
\end{equation}
A single-level prior will handle the case of a generous cap or a saturated denominator. In the remaining regime, we compare several levels of a prior. The comparison forces the learner to pay for finding columns whose useful entries it could plausibly have accounted for.

\subsection{An experiment with extra information}
Give the learner a table of \(L\) independent responses in every cell before any list is submitted. After each commitment it receives the latent description of that row specified below. It may also draw up to \(N\) additional responses in total, in arbitrary cells of already committed rows. The table supplies every pre-commitment observation of an original policy. Its queries in committed rows can be made from the additional budget. This experiment therefore helps the learner, even when the original policy is given the entire label sequence. Fix the independent random seed and the labels. Break simultaneous submissions into a fixed order and reveal a row's description immediately after its list is submitted.

Let \((\mathcal F_s)\) be the observed filtration. The initial table is in \(\mathcal F_0\). Index each subsequent draw, list submission and disclosure as a separate event, padding at the end if needed. Write \(\sigma_t\) for the instant immediately after the \(t\)-th list is submitted and before its description is disclosed. In particular the current row and its excluded columns are \(\mathcal F_{\sigma_t}\)-measurable. A comparison at a stopped history always uses two configurations compatible with every disclosure so far. Since the same observed history induces the same actions, its likelihood ratio contains only reward likelihoods. We specify any additional conditioning separately.

\mhead{Scales.}
Set \(A=10^4\), \(\rho=10^{-4}\), \(T=\floor{\rho m}\), and \(\gamma=10^{-9}\). We use the following choices.
\begin{center}
\begin{tabular}{@{}lll@{}}
\toprule
Case & Condition & Number \(n\) of base items\\ \midrule
Single level & \(L\ge h\) or \(\ceil{AD}\ge h\) & \(\ceil{Ah}\)\\
Several levels & \(L<h\) and \(\ceil{AD}<h\) & \(\ceil{AD}\)\\
\bottomrule
\end{tabular}
\end{center}
Let \(\eta=c_*\min(1/n,B)\) for a sufficiently small channel-dependent constant \(c_*>0\). In either case \(\eta\asymp\min(1/D,B)\). Indeed, for \(L\ge h\), \(B\le2/h\), and for \(\ceil{AD}\ge h\) the two denominators \(h,D\) are within a constant factor. We first work with sufficiently large \(m\). The finite remainder is treated at the end of the proof.

\subsection{A prior with hidden row types}\label{sec:prior}
Choose \(f=\floor{m/2}\) filler rows uniformly at random. Each has \(32n\) numbered slots, for a total of \(S_f=32nf\). The other \(u=m-f\) rows are ordinary and can each receive at most one peak. These row types are hidden.

Set \(n_r=2^r n\). In the single-level case every column has type 0. Otherwise let \(J\) be the least positive integer with \(n_J\ge100h\). Draw types independently across columns with probabilities
\[
 w_r=\gamma\exp(-.03 n_r)\quad(1\le r\le J),\qquad
 w_0=1-\sum_{r=1}^J w_r.
\]
The items of a column of type \(r\) are as follows.
\begin{itemize}
\setlength{\itemsep}{2pt}
\item There are \(n\) base items if \(r=0\) and \(2n\) otherwise. Each has mass \(\eta\). Independently with probability \(\alpha=\gamma/n\) it becomes an ordinary peak. Otherwise it is a filler.
\item When \(r>0\), for each \(1\le l<r\) add \(2n_l\) ordinary peaks of mass \(\eta/n_l\) each. At level \(r\) add \(n_r\) ordinary peaks of mass \(\eta/n_r\) each.
\end{itemize}
The last level is level zero if \(r=0\). It always has \(n_r\) items and total mass at least \(\eta\). The learner will see an item's level upon disclosure, but receives no explicit flag indicating the last level.

Let \(K\) be the total number of ordinary peaks and \(G_f\) the number of fillers. Condition the counts on \(K\le m/8\). Place the peaks uniformly without replacement in the ordinary rows. Independently given the counts, inject the fillers uniformly into the numbered slots, conditional on no two fillers from one column landing in the same row. This second conditioning is performed separately for each count vector. It leaves the distribution of counts unchanged. It is feasible since \(G_f\le2mn\) and at most \(64n^2\) slots are forbidden by the other items of a column at any insertion. Here \(n=O(1+\log m)\).

Before the first conditioning, the expected number of peaks per column is at most
\(2\gamma+3\gamma\sum_{z\ge1}z e^{-.03z}<3.4\cdot10^{-6}\).
Markov's inequality then gives \(\E K\le4\cdot10^{-6}m\) after conditioning. In the several-level case the expected number of columns of type \(J\) is at most \(2m\gamma e^{-3h}=o(d)\) as \(h\) grows.

\mhead{From items to probabilities.}
For a full discrete configuration \(\zeta\), including colors and numbered slots, let \(X_{ij}=X_{ij}(\zeta)\) be the mass in a cell, zero if empty. Write \(b_i,c_j\) for its row and column totals and \(\bar b=m^{-1}\sum_i b_i\). Define
\begin{equation}
 P_{ij}=X_{ij}+\frac{1-b_i+\bar b-c_j}{m}.
 \label{eq:center}
\end{equation}
Both margins are one. We have \(b_i\le32n\eta\) and \(c_j\le(2n+2J)\eta\), where \(J=0\) for the single level. Since \(J=O(n)\), we may take \(c_*\) small enough that the second term is between \(1/(2m)\) and \(2/m\). All response parameters of the prior are bounded away from zero and one. A peak in an ordinary row is uniquely best and leads by at least half its mass in \(P\), since \((2n+2J)\max(n_J,1)=O((1+\log m)^2)=o(m)\). In the single-level case \(c_j=\bar b=n\eta\).

Upon committing, a row reveals its type and either its peak's column and level or its emptiness, or, for a filler row, the column or vacancy of each numbered slot. This disclosure excludes column types, global item identifiers and the dense correction in~\eqref{eq:center}. In the single-level case the local contents do determine the full row. In the several-level case we give no extra information about the dense correction.

\mhead{Counting configurations.}
Write \(N_j,R_j,F_j\) for a column's base count, base peak count and filler count, and \(A_{jl}\) for its positive-level counts. Let \(Z(\boldsymbol F)\) be the probability of no same-column collisions under unconditional filler injection given the counts. Denote a falling factorial by \((v)_s=v!/(v-s)!\). For fixed row types the prior weight of a particular placement, up to a common normalizer, is
\begin{equation}
 \omega(\zeta)=\frac{\prod_j\big[w_{r_j}N_j!\,\alpha^{R_j}(1-\alpha)^{F_j}
                  \prod_{l\ge1}A_{jl}!\big]}
 {(u)_K(S_f)_{G_f}Z(\boldsymbol F)}.
 \label{eq:prior}
\end{equation}
Here \(w_0=1\) for the single level. The factorials for identical peaks and identical fillers cancel the corresponding denominators in the binomial label probability. Slots are distinguishable, copies in the same column and level are not. Adding fillers to a column can only decrease \(Z\), by restricting a larger labelled injection. Removing one filler from column \(j\) gives
\begin{equation}
 \frac{Z(\boldsymbol F)}{Z(\boldsymbol F-e_j)}
 \ge 1-\frac{64n^2}{S_f-G_f+1}\ge\tfrac12 .
 \label{eq:collision}
\end{equation}
To see this, place the last labelled item after the other fillers and count the forbidden slots.

\subsection{Enough early decisions concern empty ordinary rows}
\begin{lemma}\label{lem:empty}
For all sufficiently large \(m\), at least \(0.4T\) of the first \(T\) submissions are from empty ordinary rows in expectation.
\end{lemma}
\begin{proof}
Fix a filler row \(i\) and an ordinary row \(g\) in a configuration. Exchange their complete contents and row types. Their prior weights agree. Stop at the first submission by either row, just before the disclosure. The two laws differ only in the two initial table rows, since every other row's response distribution is unchanged. The difference vector between the two rows of \(P\) is the corresponding difference of rows of \(X\) projected off the constant vector. The KL divergence between the stopped experiments is at most
\(C n L\eta^2\), by the Bernoulli bound and the absence of collisions.
If \(L<h\), then \(L\eta\le2c_*\) and \(n\eta\le c_*\). If \(L\ge h\), then \(n\le Ah+1\) and \(L\eta^2\le4c_*^2/h\). In either case choose \(c_*\) so that total variation is at most \(\rho/100\).

Compare the event that \(i\) is among the first \(T\) submissions and precedes \(g\). Averaging the comparison over configurations and summing over ordered pairs gives
\[
 (u-T)\E T_f\le f\E T_o+m^2\rho/100 ,
\]
where \(T_f,T_o\) count filler and ordinary rows in the first \(T\) submissions. Indeed, each early filler row precedes at least \(u-T\) ordinary rows, while after swapping each early ordinary row can precede at most \(f\) filler rows. Now \(T_f+T_o=T\) and \(\E K\le4\cdot10^{-6}m\), giving the claim.
\end{proof}

\subsection{Which moves preserve a history?}\label{sec:moves}
Only rows that have yet to disclose their contents may be changed in the comparisons below. A row that has just submitted, but has yet to disclose, is included. For \(L<h\) all cells are eligible. A change that adds or removes one item of mass at most \(\eta\), together with its row correction in~\eqref{eq:center}, costs at most \(C L\eta\) in absolute log likelihood on the affected row of the initial table, by bounded derivatives. For sufficiently small \(c_*\) this is at most .01. Moving an item between rows in the same column changes only those two rows, including their dense row corrections. A change in column totals will be handled separately in Appendix~\ref{sec:upgrade}.

For \(L\ge h\) we use only the single-level prior. Let \(Y_{ij}\) denote the initial success counts and \(\mu_0=\varepsilon+\delta/m\). Mark cells satisfying
\[
 |Y_{ij}-L\mu_0|>C_0\sqrt{Lh}
\]
and rows for which the average of these absolute deviations exceeds \(C_0\sqrt{Lh}\). Every true mean differs from \(\mu_0\) by at most \(C\eta\). For a sufficiently large constant \(C_0\), the probability of a cell mark is at most \(e^{-20h}\) by Hoeffding. The same bound holds for row marks by convexity of the exponential applied to the average absolute deviation and the two one-sided Hoeffding moment bounds. These estimates hold conditional on each configuration.

Only move items between unmarked cells of unmarked rows. On an equal-mass move, the two affected rows have the same column corrections as before. Along the interpolation, the absolute score in a cell at parameter \(\theta\) is bounded by \(C(|Y_{ij}-L\mu_0|+CL\eta)\). The size of the change is at most \(\delta\eta/m\) on the row correction and \(\delta\eta\) in the moved cell. Thus the absolute log cost per affected row is bounded by \(C(C_0\eta\sqrt{Lh}+L\eta^2)\le .01\), reducing \(c_*\) after choosing \(C_0\).

Call an item \emph{available} if it is in an undisclosed row and neither the row nor its cell is marked. For \(L<h\) the marks are absent. Discard from the analysis histories with more than \(10^{-3}m\) marked rows, and columns with more than \(10^{-3}m\) marked cells. The first event has probability at most \(10^3e^{-20h}\). The expected number of such columns is at most \(10^3m e^{-20h}\). These bounds will also allow us to discard marked receiver cells directly when summing over omissions.

\subsection{What further sampling can reveal}\label{sec:future}
\begin{lemma}[Disclosures after a stopping time]\label{lem:future}
At any observed stopping time before the \(T\)-th disclosure, fix a column \(j\) and a level with at most \(2a\) items, where \(a=n_r\) for its level \(r\). Assume the row and column mark bounds above. Conditional on the history at that time and additionally on the row types and the vector of column types and counts, without revealing undisclosed placements, the probability that at least \(a/8\) further available items of this level are disclosed by time \(T\) is at most \(e^{-a/16}\).
\end{lemma}
\begin{proof}
The extra conditioning fixes the level sizes. It leaves the available count at the stopping time random. In particular we do not condition on the event that many items are still available. Fix the history immediately before the next disclosure, which specifies the row to be revealed. A movable ordinary peak can be moved to any of at least \(m/8\) undisclosed, empty ordinary rows with eligible cells in column \(j\). This follows from \(u-K-T-2\cdot10^{-3}m-1\ge m/8\). For every resulting configuration, at most \(2a\) reverse choices are possible. The comparison has likelihood ratio at most two in either direction by Appendix~\ref{sec:moves}, and prior weights agree. Hence the conditional probability of revealing such an item in an ordinary row is at most \(32a/m\).

For an available filler, the number of eligible empty slots in other undisclosed filler rows is at least \(6mn\). Indeed exclude the current row, marked or disclosed rows and rows already carrying column \(j\), then subtract at most \(2mn\) occupied slots. There are at most \(2a\cdot32n\) reverse choices. The same argument bounds the probability by \(64a/m\). A row cannot reveal two items of the column. Crucially these moves keep all column totals and the contents of every previously disclosed row fixed. All likelihood factors from additional observations of those rows cancel in the comparison.

If \(V\) indicates a new disclosure counted here, its conditional exponential moment is at most \(\exp(64(e-1)a/m)\). Iterating over at most \(T\) remaining submissions and applying Markov's inequality gives \(\exp[-a/8+64\rho(e-1)a]\le e^{-a/16}\). The bounds apply given the history just before each submission's disclosure. The tower property therefore allows intervening adaptive sampling.
\end{proof}

\mhead{The single-level case.}
Each column starts with \(n\) items in distinct rows. Conditional on the configuration, the row data are independent. A union bound within a row and a binomial tail show that at least \(3n/4\) items are initially available in each column except with probability at most \(e^{-n}\) per column. For \(L<h\) all are initially available. Applying Lemma~\ref{lem:future} from time zero, the expected number of columns with fewer than \(3n/8\) available items at any time up to \(T\), apart from the mark exceptions, is at most
\(m(e^{-n}+e^{-n/16})\). This is less than \(10^{-6}d\) since \(n\ge Ah\). This argument is independent of \(N\).

\subsection{Why a column is hard to certify as exhausted}\label{sec:upgrade}

We now treat the several-level case. Here \(L<h\), \(n<h\), \(n\ge A H\) and \(\Gamma\le \exp(h/A)\). We need the following bound only as \(h\) grows. For bounded \(h\) use the single-level construction with \(n=\ceil{Ah}\), which loses only a constant factor in~\eqref{eq:target}. Unlike the preceding proof, a union bound over \(m\) columns with failure \(e^{-c n}\) would be too costly.

\mhead{A column sampling threshold.}
Count only post-commitment observations towards the threshold \(K_c=\ceil{m^2/h^4}\) per column. At most \(N/K_c\le d\Gamma h^4\) columns ever reach it. We compare configurations at any history through a column's first crossing, including the crossing observation. A modification that adds total mass \(\Delta\) in column \(j\) adds a common shift
\[
 v_l=\delta\Delta(m^{-2}-m^{-1}\ind\{l=j\})
\]
to the response mean in column \(l\), besides changing the sparse cells and row corrections of the receiving rows. In our modifications \(\Delta\le (n+1)\eta\). On the entire initial table, adding one item of mass \(y\) changes the sum of absolute response-mean differences by at most \(4\delta y\), by~\eqref{eq:center}. Thus, including its dense correction, each added item costs at most \(C L\eta\le .01\) in absolute log likelihood there.

For post-commitment observations write \(Z_s=(W_s-\theta_s)/[\theta_s(1-\theta_s)]\), where \(\theta_s\) is the actual conditional mean under a fixed source configuration. Under this fixed source law the \(Z_s\) are bounded martingale differences, and the choice of column is predictable. A score depends on the source configuration. The learner need not know it. With failure probability at most \(2e^{-8h}\) the absolute partial sums of all scores are at most \(C\sqrt{Nh}\) throughout the experiment. For a given column the corresponding bound through its first \(K_c\) observations is \(C\sqrt{K_c h}\) with the same failure probability. To see this, apply the maximal exponential inequality to the score sum with either sign, subtracting \(C\lambda^2\) in the exponent per included observation, and optimize \(\lambda\). Stop the column process at \(K_c\). By Taylor expansion, since only the shifts \(v_l\) affect post-commitment data, their total log likelihood cost before this crossing is at most
\[
 C\left(\frac{\sqrt{Nh}}{m^2}+\frac{\sqrt{K_ch}}{m}
                 +\frac{N}{m^4}+\frac{K_c}{m^2}\right)=o(1).
\]
Indeed \(N/m^4=\Gamma q/m\), \(K_c/m^2\le h^{-4}+m^{-2}\) and \(m\ge1/q\). At any comparison we impose the score bounds only on the source and only up to the observed history. The expected number of columns ever violating them, counting a global failure against all columns, is at most \(4m e^{-8h}=o(d)\). No conditioning on a future success event is needed.

\begin{lemma}[Before the threshold]\label{lem:upgrade}
Fix an observed history up to the \(T\)-th submission and a column \(j\) with at most \(K_c\) post-commitment observations. Let \(B_j\) be the event that the source satisfies the score bounds up to this history, \(K\le m/16\), column \(j\) has type \(r<J\), and fewer than \(n_r/2\) of its last-level items are available. The posterior probability of \(B_j\) given this history is at most \(C e^{-.13n}\).
\end{lemma}

\begin{proof}
We compare the posterior weight of source configurations in this event to that of configurations obtained by raising the type of column \(j\) by one. We leave all disclosed items in place and add new items only in undisclosed rows. At a fixed history the actions, submission times and disclosed descriptions agree. The posterior ratio therefore factors into a prior ratio and a likelihood ratio. The likelihood cost of adding at most \(3n_r\) items is at most \(.08 n_r\) by the preceding bounds for sufficiently large \(h\). We do not condition on the column type or counts when making this comparison.

Let \(a=n_r\). Suppose first that \(r>0\). Add \(a\) ordinary peaks at level \(r\), and \(2a\) at the new level \(r+1\). This adds mass \(2\eta\). There are at least
\[
 \frac{(.98)^{3a}(u-K)_{3a}}{a!(2a)!}
\]
choices, since at most \(T\) ordinary rows have been disclosed, \(K\le m/16\), and \(3n_J=O(h)=o(m)\). They all satisfy the prior truncation. By~\eqref{eq:prior}, the prior ratio, target over source, equals
\[
 \frac{w_{r+1}}{w_r}
 \frac{(2a)!}{a!}\frac{(2a)!}{(u-K)_{3a}} .
\]
For a fixed target, every new-level item must be removed to recover a source. At least \(\ceil{a/2}\) of the old level were already disclosed, so the number of reverse choices is at most \(\binom{2a-\ceil{a/2}}a\).

When \(r=0\), add \(n\) fillers and \(2n\) level-one ordinary peaks, of total mass \((n+1)\eta\). The same lower count for placements becomes
\[
 (.98)^{3n}\frac{(S_f-G_f)_n(u-K)_{2n}}{n!(2n)!}.
\]
For each new filler, avoid previously disclosed rows and rows already containing column \(j\). At most \(32n(T+2n)\) slots are excluded for these reasons and at least \(S_f-G_f-n\) slots are free. This proves the stated slack for large \(m\). The prior ratio is at least
\[
 \frac{w_1}{w_0}(1-\alpha)^n
 \frac{(2n)!}{n!}\frac{(2n)!}{(S_f-G_f)_n(u-K)_{2n}},
\]
using the monotonicity of \(Z\) in~\eqref{eq:prior}. Again the reverse count is at most \(\binom{2n-\ceil{n/2}}n\). No base item already disclosed can be one of the added fillers.

For a fixed type, sum the posterior weights of target configurations over all forward moves. The sum is at most the total target weight times the maximum reverse multiplicity. For each source it is at least the number of forward moves times the source weight times the lower prior and likelihood ratios. The falling factorials cancel separately for each source, even when its counts differ from those of other sources. For each fixed type the total posterior weight of targets is at least the weight of sources times
\[
 c\,e^{-.08a-.06a}(.98)^{3a}
 \frac{\binom{2a}a}{\binom{2a-\ceil{a/2}}a}
 \ \ge\ c\,e^{.13a}.
\]
Here \((1-\alpha)^n\ge1-\gamma\), the binomial ratio is at least \(2^{\ceil{a/2}}\), and
\(\tfrac12\log 2+3\log(.98)-.14>.13\).
Target types for different source types are disjoint. Summing and using \(a\ge n\) proves the claim.
\end{proof}

\mhead{Applying the two comparisons in order.}
At each list submission, before disclosure, consider any \(d\) columns omitted from the current list. For those below the threshold, Lemma~\ref{lem:upgrade} charges at most \(C d e^{-.13 n}\) in conditional expected exceptional counts, apart from the separate score, type and peak-count exceptions. The omitted columns are specified by the history.

For each \(j\), let \(\tau_j\) be the first time it reaches \(K_c\) post-commitment draws, with \(\tau_j=\infty\) if this does not happen before the \(T\)-th disclosure. Write \(B_j(\tau_j)\) for the conjunction in Lemma~\ref{lem:upgrade} evaluated at a finite crossing. The tower property gives
\begin{align}
 \E\sum_{j:\tau_j<\infty}\ind\{B_j(\tau_j)\}
 &=\sum_j\E\!\left[\ind\{\tau_j<\infty\}
   \Prb\big(B_j(\tau_j)\mid\mathcal F_{\tau_j}\big)\right]\nonumber\\
 &\le C e^{-.13n}\sum_j\Prb(\tau_j<\infty)
 \le C e^{-.13n}d\Gamma h^4 . \label{eq:charge}
\end{align}
The conditional probability is used only on finite crossings. In particular the bound is charged to the number of columns actually investigated to this depth. Bounding a fixed column and multiplying by \(m\) would lose this property.

Let \(a=n_r\) be the size of that column's last level. If the available count ever falls below \(3a/8\) after entry and by the \(T\)-th disclosure, either it was below \(a/2\) at entry or at least \(a/8\) items were subsequently disclosed. The first possibility is covered by~\eqref{eq:charge}, apart from the score and last-type exceptions of expected count \(o(d)\) and the global event \(K>m/16\), charged once. For the second possibility, apply Lemma~\ref{lem:future} at entry and integrate out the additional conditioning. This gives at most \(e^{-n/16}d\Gamma h^4\) further exceptional columns in expectation. These terms are \(o(d)\) since \(n\ge A\max(H,1+\logp\Gamma)\).

The order of the two bounds matters. The column type is unknown in~\eqref{eq:charge}. The subsequent moves preserve that type, so it can then be fixed for the analysis. The second bound never conditions on the first comparison having succeeded.

\subsection{Converting available mass into regret}\label{sec:finish}
At each of the first \(T\) submissions consider its row \(i\) before disclosure. Call a pair \((i,j)\) eligible in a source configuration if row \(i\) is ordinary and empty, \(K\le m/16\), the cell and row are unmarked, the column and row mark counts satisfy Appendix~\ref{sec:moves}, and the last level in column \(j\) has at least \(3n_r/8\) available items. In the single-level case \(r=0\). Eligibility uses only the configuration and the current history.

Among the \(Td\) pairs obtained from the omitted columns, at least \(0.2Td\) are eligible in expectation. To verify this, Lemma~\ref{lem:empty} supplies at least \(0.4Td\) before exceptions. The event \(K>m/16\) costs at most \(16(4\cdot10^{-6})Td\). When marks are used, the expected number of affected receiver rows is at most \(me^{-20h}\), and the expected number of marked cells over the full table is at most \(m^2 e^{-20h}\). After division by \(T\) and \(Td\), respectively, both fractions are less than .001 for large \(m\), using \(T\ge \rho m/2\) and \(q=e^{1-h}\). The global and per-column mark exceptions in Appendix~\ref{sec:moves} cost at most another .001 fraction. The single-level estimate after Lemma~\ref{lem:future}, or the pre-threshold and post-threshold counts above, covers the remaining exceptions. In particular the estimate for columns that reach the threshold may be multiplied by \(T\), since a column may be excluded in many rows.

Fix one submission history \(\calH\). We claim
\begin{equation}
 \E[X_{ij}\ind\{i\text{ ordinary}\}\mid\calH]\ge
 c\frac{\eta}{m}\Prb\{(i,j)\text{ eligible}\mid\calH\}.
 \label{eq:mass}
\end{equation}
If the last level is positive, move an available peak from its donor row to \(i\). For a specified donor this is injective and costs a factor at most two in likelihood. The prior is unchanged. Weight each move by the mass of the peak. The total moved mass over the choices of donor is at least \(3\eta/8\) per eligible source, and a target has at most \(m\) possible donors. This proves the bound for those sources. The same argument works when an available ordinary base peak exists in a type-zero column.

Otherwise there are at least \(3n/8\) available fillers in the type-zero column. Convert one such filler into an ordinary peak in row \(i\). The column total does not change, and only two undisclosed rows change. By~\eqref{eq:prior}--\eqref{eq:collision}, the prior ratio is at least
\[
 \tfrac12\,\frac{\alpha}{1-\alpha}\frac{S_f-G_f+1}{u-K}.
\]
The likelihood ratio is at least \(1/2\). At most \(S_f-G_f+1\) choices of an empty slot recover a source. The target counts determine the source counts, so we can divide by this multiplicity separately for each stratum and sum. The result is at least a constant times \(n\alpha\eta/m=\gamma\eta/m\) times the source probability. Base conversion and base relocation can overlap on the target side, costing at most a factor two. Different positive levels are distinguished by the level of the peak in row \(i\). This proves~\eqref{eq:mass} without a factor for the number of levels.

For the omitted set \(E_i\), the row loss in response mean is at least
\(\frac{\delta}{2}\ind\{i\text{ ordinary}\}\sum_{j\in E_i}X_{ij}\) on every path. Filler mass is never counted as regret. Taking expectations in~\eqref{eq:mass} and summing over the eligible pairs proves a lower bound \(c\delta Td\eta/m^2\gtrsim q\min(1/D,B)\).

Finally, any bounded range of \(m\) omitted by the preceding asymptotic inequalities can be covered by~\eqref{eq:permutation}. Use \(\tau=c_m/\sqrt L\). Compare the initial table with the common low-mean experiment. Its joint divergence is at most \(C m L\tau^2\). Before the very first disclosure the reference omits the best column with probability at least \(1/m\). Choose \(c_m>0\) small enough for total variation at most \(1/(2m)\). The first submission alone gives \(\Omega_m(1/\sqrt L)\) average loss. This suffices since \(B\le2/\sqrt L\), and the minimum over a fixed finite range is positive. This completes the proof of Theorem~\ref{thm:rates}.

\section{Proof of Theorem~\ref{thm:margins}}\label{sec:robustproof}

\subsection{No column constraint}
Fix either access rule. The equality for \(\mathcal S_m\) is nonasymptotic. Consider a single-row decision problem with an unknown probability vector \(p\) and a random visit count \(V\sim\Bin(N,1/m)\). The parameter is chosen before \(V\) is drawn. The row policy observes \(V\) and may adapt to it, with the same cap, list and loss as before. Write
\[
 v=\inf_\sigma\sup_p \E_{V,p}^{\sigma}
      \left[\delta\left(\max_j p_j-p_{\widehat j}\right)\right].
\]
There is a least favorable prior \(\pi_0\) on the simplex attaining this value in the Bayes problem. Indeed there are finitely many deterministic policies including their choices at every possible count. Their vector of risks is continuous in \(p\), hence has compact image. Apply finite-dimensional minimax to its convex hull and the simplex over policies. In particular the same prior is used for every realized \(V\).

Use \(\pi_0^{\otimes m}\) in the full problem. Fix a row \(i\) and a joint staggered policy. Given \(V=v_i\), a one-row learner simulates the entire label sequence conditional on row \(i\) appearing \(v_i\) times, and independently simulates the parameters and reward streams for all other rows from their priors. It runs the joint policy, supplying its real observations only for row \(i\). Should a list become binding, the simulation continues under the same access rule. The simulated decisions obey the one-row cap and commitment constraint. The resulting Bayes risk for row \(i\) is at least \(v\). The simulation respects either access rule. It also accounts for the dependence of the row counts. Averaging proves \(R^{\mathrm{stag}}_k(\mathcal S_m)\ge v\).

Conversely, run a one-row minimax policy separately in each row. Pause each policy when ready to submit. Once all are ready, submit all lists and resume the policies. Each row has the required marginal count law and risk at most \(v\) for every fixed row parameter. Hence
\[
 R^{\mathrm{stag}}_k(\mathcal S_m)
 =R^{\mathrm{sim}}_k(\mathcal S_m)=v.
\]
The simultaneous upper bounds in Appendix~\ref{sec:local} require only row sums. The corresponding lower bounds hold on the smaller doubly stochastic class. Together they give the asserted order on every intermediate class as well. For \(k\le m/2\) or \(k=m\) these same comparisons settle both protocols.

\subsection{The remaining lower bound}\label{sec:tol}

We work under full access. The exact-margin subclass supplies the baseline and the \(q\min(B,1/D)\) lower bound. If \(\beta D\le1\), then \(1/D\le\nu\le1/(D\log2)\). If \(L\ge h\), then \(B\le2/h\). In either case the exact-margin bound suffices. The same is true for bounded \(h\), with a fixed constant. It remains to show
\begin{equation}
 R^{\mathrm{stag}}_k(\cP_m(\beta))\gtrsim
 q\min\{B,1/H,\nu\}\qquad(\beta D>1,\ L<h,\ h\ \text{large}).
 \label{eq:toltarget}
\end{equation}
In the remainder of the proof \(\nu=\beta/\log(1+\beta D)\). We use the same enhanced experiment, filtration and first \(T=\floor{\rho m}\) submissions as in Appendix~\ref{sec:hard}.

\mhead{Why a second family of items is needed.}
A change of type in the prior of Appendix~\ref{sec:prior} can now use some of the tolerance in a column sum. This keeps every disclosed row unchanged. After sufficiently many changes we have to pay for added peaks by removing mass elsewhere in the same column. We therefore place extra filler items in reserve. At most \(O(1+\log(\beta D))\) levels require a direct change in the column sum. A second family of peaks protects the reserve against a learner that targets columns where many reserve items have already been seen.

\subsection{Construction and margins}\label{sec:resprior}

Use \(A=10^4,\ \gamma=10^{-9}\) and \(\rho=10^{-4}\) as before. The primary family has base size \(n=10^4\) and levels \(n_l=2^l n\), ending at the least \(J\ge1\) with \(n_J\ge100h\). The following two choices of a reserve scale \(M\) suffice.
\begin{center}
\begin{tabular}{@{}lll@{}}
\toprule
Condition & Reserve scale \(M\) & Secondary family\\
\midrule
\(\ceil{AD}\ge h\) & \(\ceil{Ah}\) & Absent\\
\(\ceil{AD}<h\) & \(\ceil{AD}\) & Present\\
\bottomrule
\end{tabular}
\end{center}
In both cases \(AH\le M\le 2A^2D\) for large \(h\). If present, the secondary family has levels \(a_l=2^l M\) up to the least \(J'\ge1\) with \(a_{J'}\ge100h\). Put \(J'=0\) otherwise.

Fix \(c_0>0\) small, followed by a sufficiently small \(c>0\). Use masses and an integer removal count
\begin{equation}
 \eta=c\min\{B,1/H,\nu\},\qquad
 b=\ceil{\max\{2,2M\eta/c_0\}},\qquad z=2\eta/b .
 \label{eq:reserve}
\end{equation}
Thus \(z\le\min(\eta,c_0/M)\) and \(L\eta\le 2c\). The symbol \(b\) here denotes the number of reserve items removed in one change of type.

Independently for each column draw primary and secondary types \(r,s\), independently of each other. Their positive probabilities are \(w_r=\gamma e^{-.03 n_r}\) and \(v_s=\gamma e^{-.03a_s}\), respectively. Assign the remaining probabilities to zero. The corresponding column contains the following items.
\begin{enumerate}
\setlength{\itemsep}{2pt}
\item The primary items follow Appendix~\ref{sec:prior} with base mass \(\eta\) and primary type \(r\). Base items independently become ordinary peaks with probability \(\alpha=\gamma/n\).
\item For \(s>0\), add \(2a_l\) secondary ordinary peaks at each level \(1\le l<s\) and \(a_s\) at level \(s\). Each such peak has mass \(\eta/a_l\) at its level \(l\).
\item Add \(R_{r,s}=R_r+M\ind\{s>0\}\) reserve fillers of mass \(z\), with
\[
 R_r=M-b\,\#\{l:1\le l<r,\ n_l\ge100 b\}.
\]
All reserve items of a column are indistinguishable. In particular a disclosure cannot distinguish the two summands of \(R_{r,s}\).
\end{enumerate}

Let \(C_r^*\) be the primary mass plus \(R_r z\). It equals \(n\eta+Mz\) for \(r=0\) and \((2n+2r-1)\eta+R_rz\) for \(r>0\). Two bounds on the construction are
\begin{equation}
 .99M\le R_r\le M,\qquad
 \max_r C_r^*-\min_r C_r^*\le\beta .
 \label{eq:room}
\end{equation}
For the first, \(J,J'\le3H\) for large \(h\), whence
\(b J\le6H+6Mc/c_0\le .01M\).
For the second, the initial change adds \((n+1)\eta\). Each subsequent change adds \(2\eta\) until \(n_l\ge100 b\), after which removing \(b\) reserve items exactly offsets the added mass. Since \(M\le2A^2D\) and \(\beta D>1\), we have \(b\le C_A\beta D\) if \(c/c_0\) is sufficiently small. At most \(1+\log_2(100b)\le C_A'\log(1+\beta D)\) positive levels require an uncompensated increase. Their total cost, including the initial change, is at most \(C_A''\eta\log(1+\beta D)\le\beta\) by the choice of \(c\).

\mhead{Placement and information.}
Choose \(f\) filler rows and \(u=m-f\) ordinary rows as in Appendix~\ref{sec:prior}. The number \(K\) of ordinary peaks now includes both families. Its unconditioned expectation per column is at most
\(2\gamma+6\gamma\sum_{v\ge10^4}v e^{-.03v}\le3\gamma\).
Condition on \(K\le m/8\), giving \(\E K\le4\gamma m\). The expected number of columns at the maximum type of either active family is \(o(d)\). Inject all ordinary peaks uniformly into the ordinary rows. Use separate pools of \(32n\) and \(32M\) numbered slots per filler row for base and reserve fillers. Perform the two injections independently given the counts, each conditioned on no same-column collision within its own pool. One base and one reserve item may share a cell.

On disclosure the learner sees the row type, every slot's column or vacancy in each pool, or the ordinary peak's column, family and level if present. It receives no terminal-level flag and no dense correction. To obtain the prior weight multiply~\eqref{eq:prior} by
\begin{equation}
 \frac{\prod_j[v_{s_j}R_{r_j,s_j}!\prod_{l\ge1}B_{jl}!]}
      {(S_R)_{G_R} Z_R(\boldsymbol R)},
 \label{eq:resprior}
\end{equation}
using the new total \(K\) in~\eqref{eq:prior}. Here \(\boldsymbol R=(R_{r_j,s_j})_j\) counts reserve fillers, distinct from the base peak counts \(R_j\) in~\eqref{eq:prior}. The quantity \(B_{jl}\) counts secondary peaks, \(S_R=32Mf\), \(G_R=\sum_jR_{r_j,s_j}\), and \(Z_R\) is the reserve collision normalizer. The argument of~\eqref{eq:collision} applies to \(Z_R\) with \(M\) in place of \(n\).

\mhead{Centering only the secondary variation.}
With \(X\) containing all items, let \(b_i\) be its row sum, and set
\[
 e_0=0,\qquad e_s=Mz+(2s-1)\eta\quad(s>0),\qquad
 \bar e=\frac1m\sum_j e_{s_j},\qquad
 P_{ij}=X_{ij}+\frac{1-b_i+\bar e-e_{s_j}}{m}.
\]
Row sums are one. Column \(j\) has sum \(1+C_{r_j}^*-m^{-1}\sum_l C_{r_l}^*\), so~\eqref{eq:room} ensures admissibility. Since \(b_i\le32n\eta+32Mz\) and \(e_s\le c_0+6c\), the dense term lies between \(1/(2m)\) and \(2/m\) for small constants. Also \(e_s=O(h\eta)\), while any ordinary peak has mass at least \(\eta/(200h)\). Thus it leads by at least half its mass for large \(m\), uniformly even for small \(\eta\).

Swapping entire rows as in Lemma~\ref{lem:empty} preserves all column corrections. The two-row KL cost is at most
\[
 C L(n\eta^2+Mz^2)\le C(2nc^2+2cc_0),
\]
using \((x+y)^2\le2x^2+2y^2\) in cells shared by the two pools. Hence \(.4T\) empty ordinary rows are still submitted in expectation. Since \(L<h\), no marks are used. Any addition or deletion of an item of mass at most \(\eta\) in an undisclosed row costs at most .01 in initial-table log likelihood, by the argument in Appendix~\ref{sec:moves}. This bound includes the row correction and, when the secondary type changes, the corresponding column correction.

\subsection{Protecting the reserve}\label{sec:resprotect}

Call a column covered at the current history if either \(s=0\) and at least \(M/2\) reserve items are undisclosed, or \(s>0\) and at least \(3a_s/8\) secondary last-level peaks are undisclosed. We count failures only at the first \(T\) submissions and among a history-measurable choice of \(d\) excluded columns per submission.

If the secondary family is absent, start Lemma~\ref{lem:future} at time zero for the reserve pool. The same proof gives at most \(64M/m\) probability of disclosing a reserve item of a given column in the next row. There are at least \(6mM\) eligible reserve slots and at most \(2M\cdot32M\) reverse choices. There is no restriction across the two slot pools. Since \(R_r\ge .99M\), the expected number of columns ever failing coverage is at most \(m e^{-M/16}=o(d)\).

Now suppose the secondary family is present. Then \(\Gamma\le e^{h/A}\). A secondary type change adds a total mass \(\Delta=Mz+\eta\) at the first step or \(2\eta\) thereafter. It changes the dense part in disclosed rows by exactly the shift in Appendix~\ref{sec:upgrade}. In both cases \(\Delta\le c_0+2\eta=O(1)\), which is sufficient for the score and Taylor bounds there. Thus the post-commitment likelihood bound applies through the first \(K_c\) post-commitment draws in the column. In particular the same global and column score conditions fail on \(o(d)\) columns in expectation.

Fix a history through that crossing, and impose the score conditions, \(K\le m/16\) and \(s<J'\) on the source. Conditional only on the observed history, the posterior probability of these source conditions together with either of the following two events is at most \(\gamma^{-1}e^{-.06M}\).
\begin{itemize}
\setlength{\itemsep}{2pt}
\item If \(s=0\) and at least \(M/3\) reserve items have been disclosed, raise \(s\) to one. Add \(M\) reserve items and \(2M\) secondary peaks, without changing any primary item. Write \(R=R_r\le M\). The number of placements is at least
\[
 (.98)^{3M}\frac{(S_R-G_R)_M(u-K)_{2M}}{M!(2M)!}.
\]
The prior ratio from~\eqref{eq:resprior} and the shared ordinary injection is at least
\[
 \frac{v_1}{v_0}\frac{(R+M)!}{R!}\frac{(2M)!}{(S_R-G_R)_M(u-K)_{2M}} .
\]
A reverse move cannot touch the disclosed items. The resulting combinatorial gain is at least
\[
 \frac{\binom{R+M}{M}}{\binom{R+M-\ceil{M/3}}{M}}
   \ge 2^{\ceil{M/3}},
\]
since each factor in the falling-factorial ratio is at least two. Placement slack is the same as in Lemma~\ref{lem:upgrade}. The type probability contributes at least \(\gamma e^{-.06M}\), and the log likelihood cost is at most \(.03M+o(1)\le.04M\). The net exponent is at least \((\log 2)/3+3\log(.98)-.06-.04>.06\).
\item If \(s>0\) and fewer than \(a_s/2\) last-level secondary peaks remain undisclosed, raise \(s\) by one. Add \(a_s\) items at its old last level and \(2a_s\) at the next. The positive-level comparison of Lemma~\ref{lem:upgrade} gives a gain of at least \(e^{.16 a_s}\) using the same likelihood bound \(.04a_s\).
\end{itemize}
In both cases the primary counts are fixed and the target determines the previous secondary counts. The resulting target types are disjoint. This proves the posterior bound, by summing over reverse multiplicities as in Lemma~\ref{lem:upgrade}.

Apply the posterior bound to the currently selected omissions below the threshold and at each first crossing as in~\eqref{eq:charge}. For the subsequent observations, condition on the counts and types and apply Lemma~\ref{lem:future} to the reserve items if \(s=0\) or to the last secondary level if \(s>0\). The probability of at least \(M/8\) or \(a_s/8\) new disclosures, respectively, is at most \(e^{-M/16}\). In the former case \(.99M-M/3-M/8>M/2\). The expected number of exceptional crossed columns, apart from the score, terminal type and global count exceptions, is at most
\[
 d\Gamma h^4\big(\gamma^{-1}e^{-.06M}+e^{-M/16}\big)=o(d)
\]
since \(M\ge A\max(H,1+\logp\Gamma)\) in this branch. Thus coverage fails on only \(o(Td)\) selected pairs in expectation on the sources with \(K\le m/16\).

\subsection{Paying for primary upgrades}

Consider a covered column of secondary type zero, with \(r<J\), \(K\le m/16\) and fewer than half of its \(a=n_r\) last primary items undisclosed. We now compare histories at submission times regardless of the number of samples in that column. Raise the primary type by one using the placements of Lemma~\ref{lem:upgrade}. This never changes a secondary correction. Hence the likelihood of every post-commitment observation is identical for the two configurations.

If \(r>0\) and \(a\ge100 b\), remove \(b\) undisclosed reserve items of that column to pay for the added primary mass \(2\eta\). This is possible because the new peaks occupy ordinary rows and the reserve items occupy filler rows. If \(U\ge M/2\) items are available and the reserve count is \(R=R_r\le M\), there are \(\binom Ub\) ways to delete and at most \(\binom{S_R-G_R+b}b\) reverse choices. The extra prior factor is
\[
 \frac{(S_R-G_R+b)_b}{(R)_b}
       \frac{Z_R(\boldsymbol R)}{Z_R(\boldsymbol R-b e_j)} .
\]
Using~\eqref{eq:collision} for each removal, the multiplier after cancellation is at least
\[
 2^{-b}\frac{(U)_b}{(R)_b}\ge6^{-b}\ge e^{-.018a}.
\]
All other primary changes leave the reserve count unchanged. The target determines the previous count, so these cancellations hold within each count stratum.

The entire initial-table log cost is at most \(.04a\). Combining the type ratio, placement slack, likelihood and removal factor gives net exponent
\[
 \tfrac12\log 2 +3\log(.98)-.06-.04-.018>.16 .
\]
Thus the exceptional primary posterior at any such observed history is at most \(2\gamma^{-1} e^{-.16n}<10^{-6}\). This is a bound on the joint event including coverage. We do not condition on coverage to compute the posterior.

After deducting these exceptions, the global count failure of probability at most \(64\gamma\), and the exceptions of Appendix~\ref{sec:resprotect}, at least \(.2Td\) selected pairs in expectation have an empty ordinary receiver and an available last level. For positive secondary types use their last secondary level. Otherwise use the last primary level. Move its ordinary peaks as in~\eqref{eq:mass}, or convert a base filler into an ordinary peak. The reserve factor cancels in this conversion, and the receiver's peak specifies its family and level. Hence the same posterior mass bound applies with no multiplicity loss across families. Summing over ordinary receivers proves~\eqref{eq:toltarget} and completes the proof of Theorem~\ref{thm:margins}.

\clearpage
\section{Exact policy comparison}\label{sec:recursion}

We compute Table~\ref{tab:exact} by a finite-horizon dynamic program. Conditional on the row counts, put probability \(1/6\) on each permutation. A state \(s\) records remaining visits, previously queried cells in each uncommitted row, the committed lists, and six integer weights \(w_\pi\), initially all one. For a query \(a=(i,j)\), define its integer likelihood factors by
\[
 b_\pi(a,1)=1+2\ind\{\pi(i)=j\},\qquad b_\pi(a,0)=5-b_\pi(a,1).
\]
The successor \(s_{a,y}\) uses one visit from row \(i\), updates the queried cells and replaces every weight by \(w_\pi b_\pi(a,y)\). A commitment \(c\) sets the allowed list in one row, or all rows under simultaneous commitment. Under retained access the recursion then removes every query outside the submitted list. Under full access it keeps all queries in that row. Write its successor as \(s_c\).

\mhead{Recursion.}
When no visits remain, use \(\setm\) for any still uncommitted row and put
\[
 V(s)=\sum_i\max_{j\in A_i}\sum_{\pi:\pi(i)=j}w_\pi .
\]
Otherwise, taking maxima over feasible actions and ignoring empty choice sets, use
\[
 V(s)=\max\left\{
     \max_{a}\big[V(s_{a,0})+V(s_{a,1})\big],\quad
     \max_c V(s_c)
 \right\}.
\]
Every unused visit can be spent and its outcome ignored. The common denominator \(5^N\) accounts for the likelihoods of all rewarded branches. For a histogram \(n=(n_1,n_2,n_3)\) write \(s(n)\) for the start state. The probability of recommending the favored action on a uniform test row is
\[
 z=\sum_{n_1+n_2+n_3=N}
 \frac{N!}{3^N\prod_i n_i!}\,\frac{V(s(n))}{3\cdot6\cdot5^N}.
\]
The reported power is \((1+2z)/5\). All operations up to the displayed decimal rounding are exact. For \(N=3,\ k=1\) under full access the conditional values are
\begin{center}
\begin{tabular}{@{}cccc@{}}
\toprule
Sorted counts & Probability & Simultaneous power & Staggered power\\
\midrule
\((0,0,3)\) & \(1/9\) & \(29/75\) & \(443/1125\)\\
\((0,1,2)\) & \(2/3\) & \(2359/5625\) & \(2359/5625\)\\
\((1,1,1)\) & \(2/9\) & \(469/1125\) & \(469/1125\)\\
\bottomrule
\end{tabular}
\end{center}

\mhead{Postponement and symmetry.}
A policy can store an intended list internally and defer its formal submission until the first query that would violate the cap. Under simultaneous commitment every row must then submit, including those with no remaining visits. Those rows can still learn from the other rows. A second enumeration allows all earlier submissions at \(N=3\). For \(m=2,3\) the recursions agree for every histogram, list size, protocol and access rule.

Column relabeling acts transitively on the six matrices. Randomly relabeling a uniform-prior Bayes rule and undoing the permutation on its output makes its risk constant on this family. Its worst-case risk thus equals the Bayes lower bound.
\end{document}